\documentclass[11pt]{article}

\usepackage[preprint]{acl}
\usepackage{times}
\usepackage{latexsym}
\usepackage[T1]{fontenc}
\usepackage[utf8]{inputenc}
\usepackage{microtype}
\usepackage{inconsolata}
\usepackage{graphicx}

\usepackage[table]{xcolor}
\usepackage{enumitem}
\usepackage{amsmath}
\usepackage{booktabs}
\usepackage{amssymb}
\usepackage{algorithm}
\usepackage{algpseudocode}
\usepackage{threeparttable}
\usepackage{makecell}
\usepackage{multirow}
\usepackage{tabularx}
\usepackage{colortbl}
\definecolor{ECMHeader}{HTML}{F1F3F6}
\definecolor{ECMHighlight}{HTML}{E8F2FA}

\usepackage{xcolor}

\usepackage{graphicx}
\usepackage{subcaption}
\usepackage{array}
\usepackage{float}
\usepackage{framed}

\title{TraCo: Trajectory Compilation for Recognizing Emerging Information Needs in LLM Agents}

\author{
  Qiutong Chen$^{1}$, Tingjie Wu$^{1}$,
  Xinrui Yang$^{1}$, Jianing Geng$^{1}$,\\
  \textbf{Zheli Liu}$^{1,2}$, \textbf{Carl Yang}$^{3}$,
  \textbf{Qingkai Zeng}$^{1,}$\thanks{%
    Corresponding author: \texttt{qingkai.zeng@nankai.edu.cn}.\newline
    The code will be released soon.}\\[2pt]
  {\small $^{1}$\,College of Computer Science, Nankai University}\\
  {\small $^{2}$\,College of Cyber Science, Nankai University}\\
  {\small $^{3}$\,Department of Computer Science, Emory University}\\
  {\small \texttt{chenqiutong@mail.nankai.edu.cn}}
}
\begin{document}
\maketitle

\begin{abstract}
Despite efforts to satisfy the information needs of large language model (LLM) agents, search itself can give rise to new needs that go unrecognized.
Our analysis shows that dependencies across search steps can reveal these needs before agents actively pursue them.
Many approaches rely on LLMs to infer these dependencies from interaction histories, but LLMs often struggle to integrate evidence scattered across long contexts.
A similar challenge arises in incremental program analysis, where compilers trace dependencies after a local edit to identify and recheck affected code elsewhere.
Drawing on this principle, we propose \textbf{TraCo}, which organizes search trajectories around cross-step dependencies to recognize emerging information needs.
Structural analysis links new findings to earlier ones that may warrant reexamination, while semantic analysis reassesses them together to determine what to verify and why.
Across three benchmarks and two LLMs, TraCo consistently outperforms the strongest baseline on the primary task metrics by up to 10.45 percentage points.
Further analysis shows that TraCo can recognize new reasons for revisiting the same question.
\end{abstract}

\section{Introduction}
\label{sec:intro}

Information needs shape what evidence large language model (LLM) agents seek  as they perform a task~\citep{yao2023react}.
Satisfying these needs provides agents with evidence to inform their decisions and answers.
To this end, prior work has explored multi-hop retrieval~\citep{xiong2021mdr}, search policy learning~\citep{jin2025searchr1}, and retrieval interface design~\citep{li2026dci,salemi2026grepseek}.
However, an agent may find everything it initially set out to find and still lack sufficient evidence to complete its task.
This is because the very process of satisfying existing information needs can give rise to new ones, even when the task itself remains unchanged~\citep{bates1989berrypicking,savolainen2012context}.

\begin{figure}[t]
    \centering
    \includegraphics[width=\columnwidth]{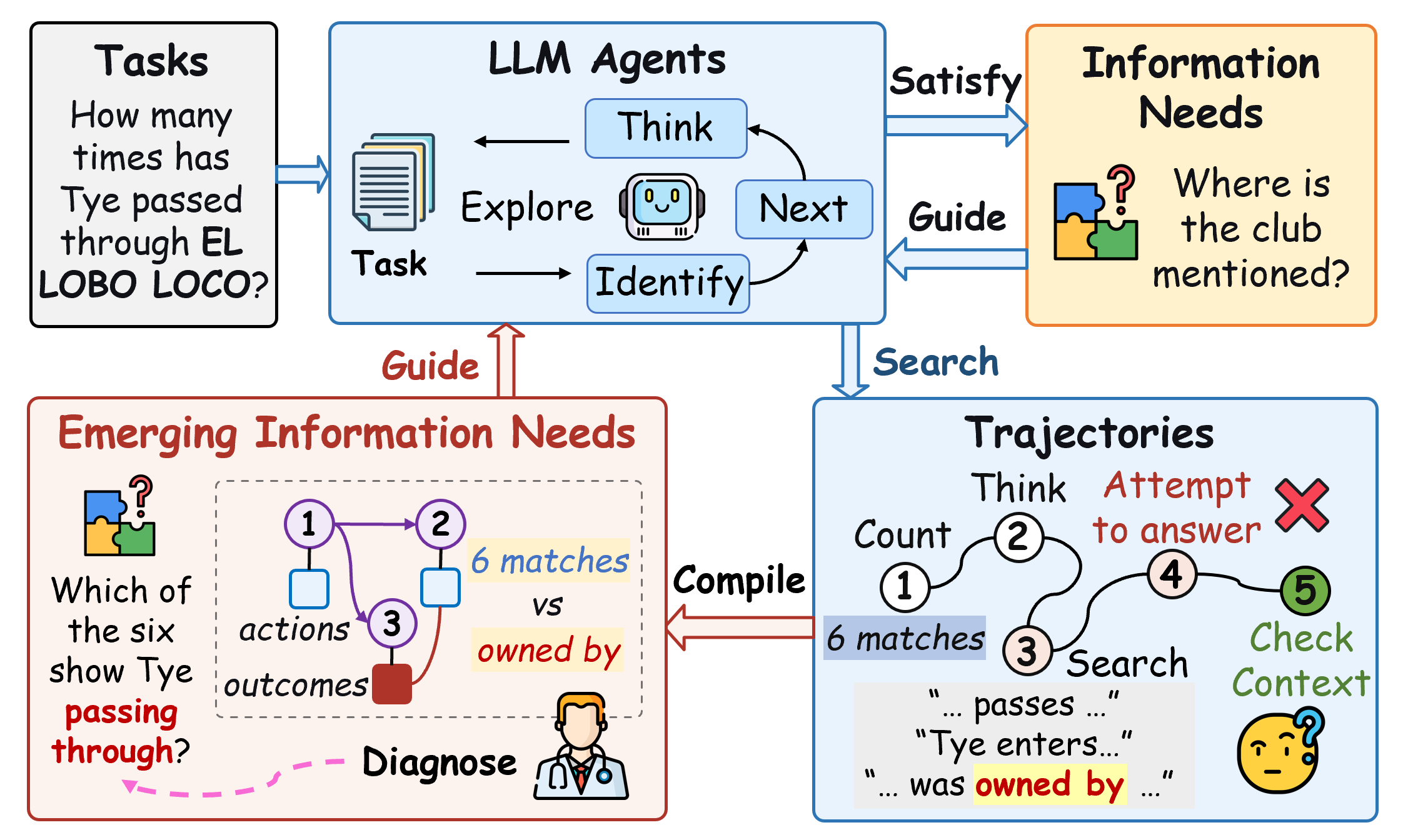}
    \caption{Overview of emerging information needs. 
    The agent finds six mentions of the club and must now check which show Tye passing through. 
    We illustrate how TraCo can recognize this need by linking and reassessing findings across steps.}
    \label{fig:motivation}
\end{figure}

\begin{figure}[t]
    \centering
    \includegraphics[width=\columnwidth]{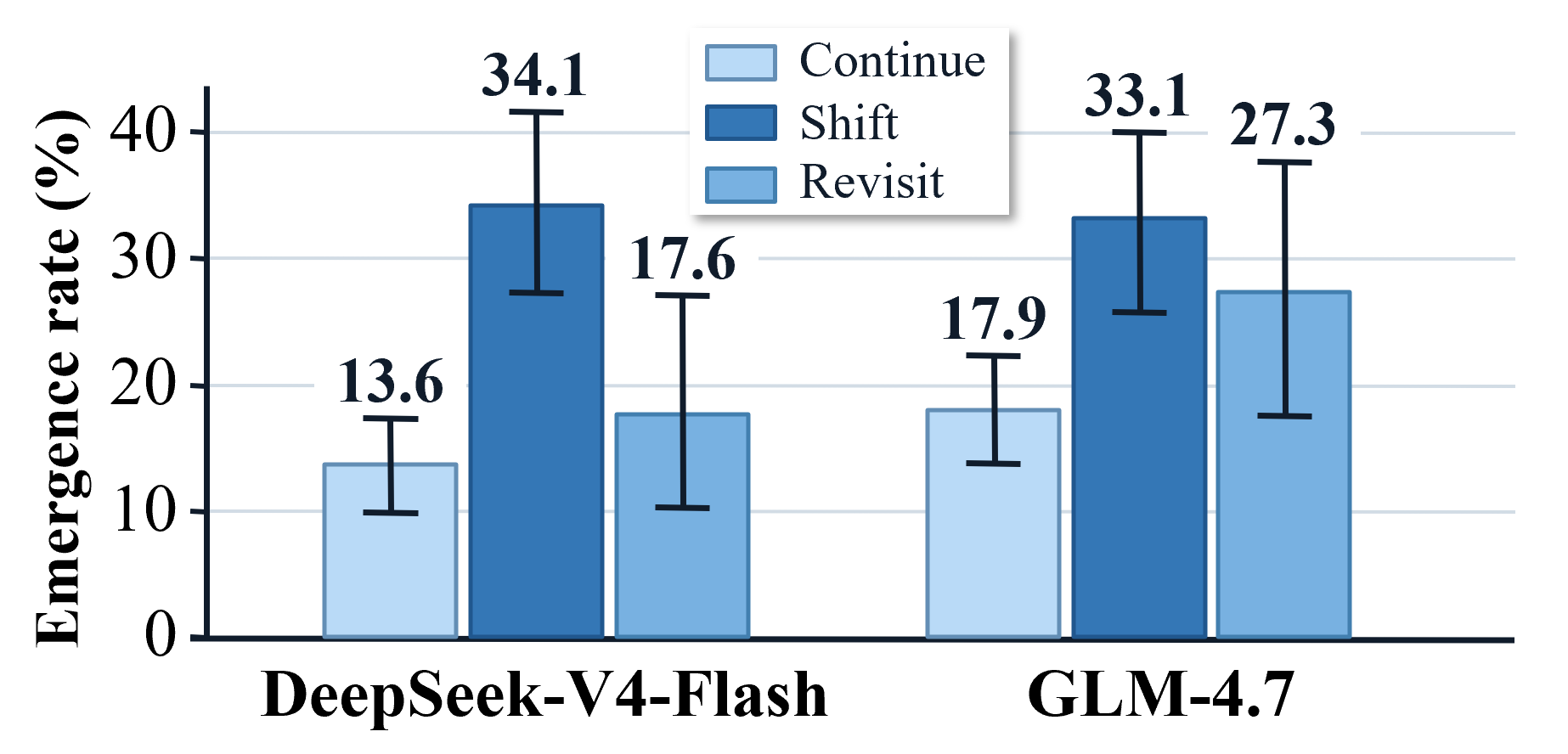}
    \caption{Emerging needs in DCI~\citep{li2026dci} trajectories on LooGLE~\citep{li2024loogle}. For each model and behavior, bars show the percentage of search transitions with a new information need. The error bars indicate 95\% bootstrap confidence intervals.}
    \label{fig:preliminary}
\end{figure}

As Figure~\ref{fig:motivation} illustrates, an agent asked how many times Tye passes through EL LOBO LOCO retrieves all six mentions of the club (Steps 1 and 3).
With irrelevant mentions mixed into the results, its first attempt to answer fails (Step 4).
At Step~5, the agent explicitly proposes examining each mention in context.
The search for mentions has itself given rise to a \textbf{new information need}.
We observe at least one such need in 64.5\% of the 200 search trajectories generated by two LLMs on the same 100 LooGLE questions~\citep{li2024loogle}.
As Figure~\ref{fig:preliminary} shows, new needs arise even when agents continue their current line of inquiry or revisit an earlier one.
More interestingly, clues to emerging needs can appear before agents explicitly pursue them.
In Figure~\ref{fig:motivation}, Step~3 already shows that one of the six matches is about ownership.

Our analysis shows that agent trajectories can reveal both \textbf{what} new information agents need and \textbf{why} they need it.
If agents could recognize these needs as they arise, they could actively seek crucial evidence they might otherwise overlook.
We therefore ask, \emph{How can LLM agents leverage their trajectories to recognize emerging information needs?}

Existing approaches recognize information needs by identifying gaps in accumulated evidence~\citep{wang2025migres,li2026s2g} or reassessing evolving conclusions~\citep{huang2026longharness}.
Many of these approaches rely on LLMs to infer cross-step dependencies directly from long interaction histories.
Yet LLMs can overlook findings buried in the middle of long contexts~\citep{liu2024lost} and struggle to connect evidence scattered far apart~\citep{baker2024inbetween}.
We observe that agent trajectories exhibit an inherent structure.
An action can build on earlier outcomes~\citep{sang2026searchatlas}, while its own outcome can shed new light on prior findings.
Organizing the trajectory around these relationships could help agents recognize emerging information needs before the next action.

A similar challenge arises in compilation.
When a program changes, a compiler can use \textit{incremental program analysis} to determine which parts need reexamination.
A local edit can invalidate unchanged code elsewhere, much as a new finding can change what an agent needs to verify about an earlier one.
To handle such nonlocal effects, a compiler employs two complementary operations.
\textit{Dependency tracking} identifies which parts of the program an edit may affect, while \textit{selective reanalysis} determines whether the affected parts still satisfy the relevant language rules~\citep{reps1983incremental}.

Drawing on these principles, we propose \textbf{TraCo} to recognize emerging information needs.
TraCo incrementally compiles an agent's trajectory into a hierarchical index and a diagnostic report.
\textit{Structural analysis} tracks action dependencies in the index and links findings that may warrant joint examination.
Upon evidence submission, \textit{semantic analysis} reassesses affected conclusions and updates the diagnostic report, specifying what to verify and why when further evidence is needed.

We evaluate TraCo with two LLMs on long-document reasoning~\citep{li2024loogle}, conversational question answering~\citep{maharana2024locomo}, and interactive decision-making~\citep{shridhar2021alfworld}.
TraCo outperforms the strongest baseline on the primary metric in all six settings by up to 10.45 percentage points.
On LoCoMo with DeepSeek Flash, TraCo achieves a recognition rate of 74.5\% even when the agent specifies neither what to verify nor why.
Among updates with a prior report and an emerging need, 41.0\% introduce a new purpose for an existing question without raising a new one.

Our contributions are threefold.
\textbf{(1)} We formalize emerging information needs as question--purpose pairs newly warranted by incoming evidence.
\textbf{(2)} We introduce \textbf{TraCo}, which adapts dependency tracking and selective reanalysis from incremental program analysis to recognize these needs in agent trajectories.
\textbf{(3)} We separately assess whether TraCo recognizes emerging needs and whether agents subsequently pursue them.

\section{Problem Definition}
\label{sec:problem_definition}

\paragraph{Problem Settings.}
Given a task $T$, an agent executes an action $a_i$ and observes its outcome $o_i$ at each step $i$, forming a search trajectory $H_t=\langle(a_i,o_i)\rangle_{i=1}^{t}$ after $t$ steps.
Before the agent chooses its next action $a_{t+1}$, we aim to identify emerging information needs from $T$ and $H_t$.
For a given question, what counts as sufficient evidence can depend on why the agent asks it.
Therefore, we represent the $k$-th information need as a pair $n_k=(q_k,p_k)$, where $q_k$ is the question to be answered and $p_k$ is the purpose of asking it.
Two information needs are equivalent if and only if their questions and purposes are semantically equivalent.

\begin{figure}[t]
    \centering
    \includegraphics[width=\columnwidth]{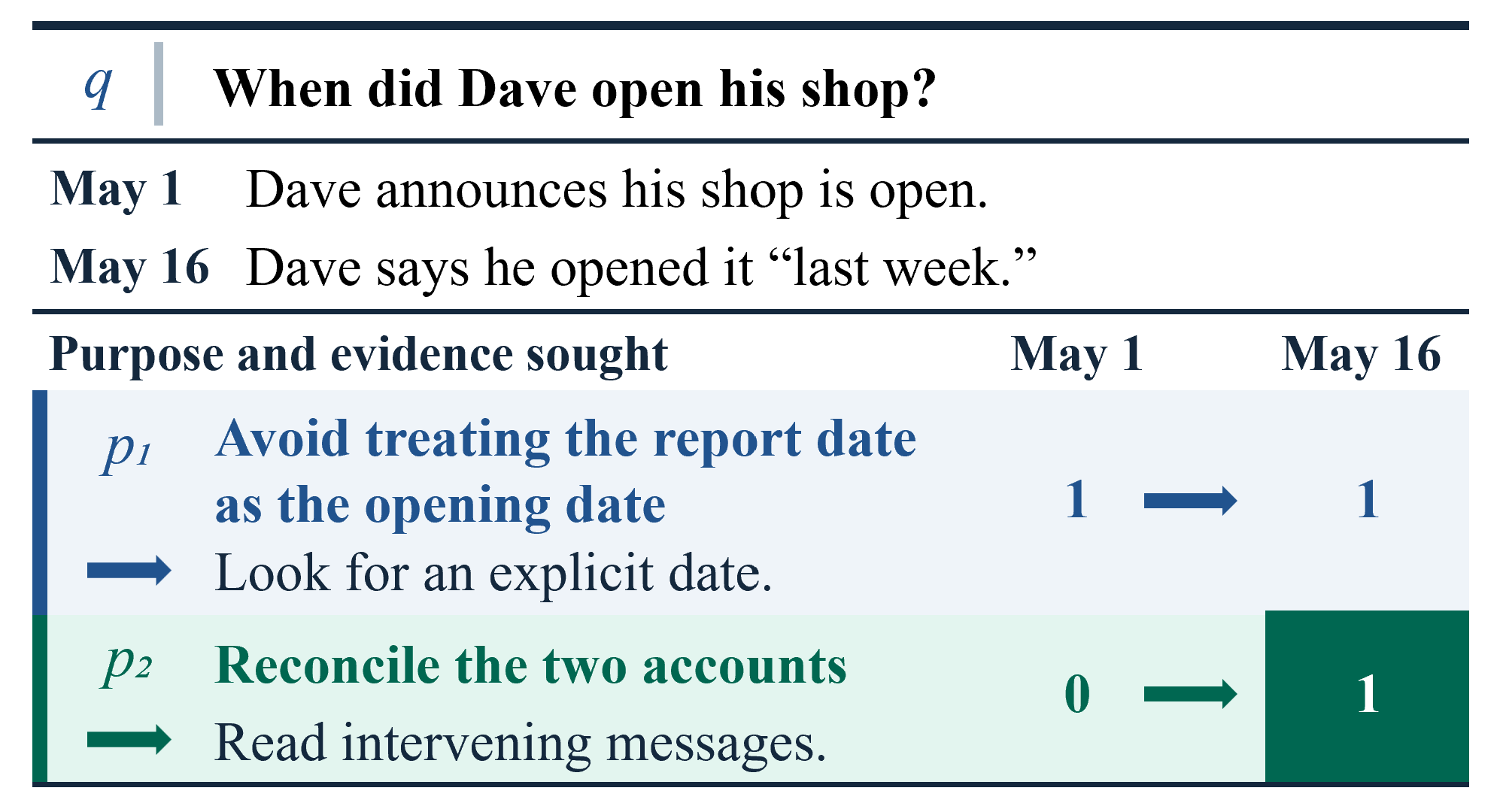}
    \caption{A new purpose for the same question.
    The May~1 and May~16 columns indicate membership in $\mathcal{N}^{\mathrm{war}}_{t^-}$ and $\mathcal{N}^{\mathrm{war}}_t$
    (1 = warranted, 0 = not warranted).}
    \label{fig:qp-pair}
\end{figure}

\paragraph{Emerging Information Needs.}
Given $T$ and $H_t$, an information need $n_k$ is \emph{warranted} if
(1) answering $q_k$ for purpose $p_k$ could affect the agent's answer or choice of action and
(2) the available information is insufficient to answer $q_k$ for that purpose.
Let $\mathcal{N}_t^{\mathrm{war}}$ and $\mathcal{N}_{t^-}^{\mathrm{war}}$ denote the sets of warranted needs after and before the latest evidence update, respectively.
Before the first update, warranted needs are determined by $T$ alone.
We define \emph{emerging information needs} as those newly warranted by the evidence received at the latest update.
\begin{equation}
    \Delta^{+}\mathcal{N}_t^{\mathrm{war}}
    = \mathcal{N}_t^{\mathrm{war}}
    \setminus \mathcal{N}_{t^-}^{\mathrm{war}}.
    \label{eq:emerging-needs}
\end{equation}
New evidence may raise a new question or give an existing one a new purpose.
Dave's second message in Figure~\ref{fig:qp-pair} leaves the opening date unclear and appears to contradict the first.
Comparing questions alone gives $\{q\}\setminus\{q\}=\varnothing$.
Accounting for purpose reveals the new need $(q,p_2)$, since $\{(q,p_1),(q,p_2)\}\setminus\{(q,p_1)\} =\{(q,p_2)\}$.

\paragraph{Recognizing Emerging Information Needs.}
To guide the agent's choice of $a_{t+1}$, the recognizer returns a possibly empty set of \texttt{question--purpose} pairs $\mathcal{N}_t^{\mathrm{rec}}=\operatorname{Recognize}(T,H_t)$.
At an update with emerging needs, recognition succeeds if the output matches at least one of them in both question and purpose, i.e., $\mathcal{N}_t^{\mathrm{rec}}\cap\Delta^{+}\mathcal{N}_t^{\mathrm{war}}\neq\varnothing$.

A need can emerge before the agent recognizes it.
Suppose the agent first requests evidence for $(q,p_2)$ one update after Dave's second message.
If the pair remains warranted, it appears in both sets in Eq.~\ref{eq:emerging-needs} and now counts as a persisting need.

\section{Methodology}
\label{sec:method}

\begin{figure*}[t]
    \centering
    \includegraphics[width=\textwidth]{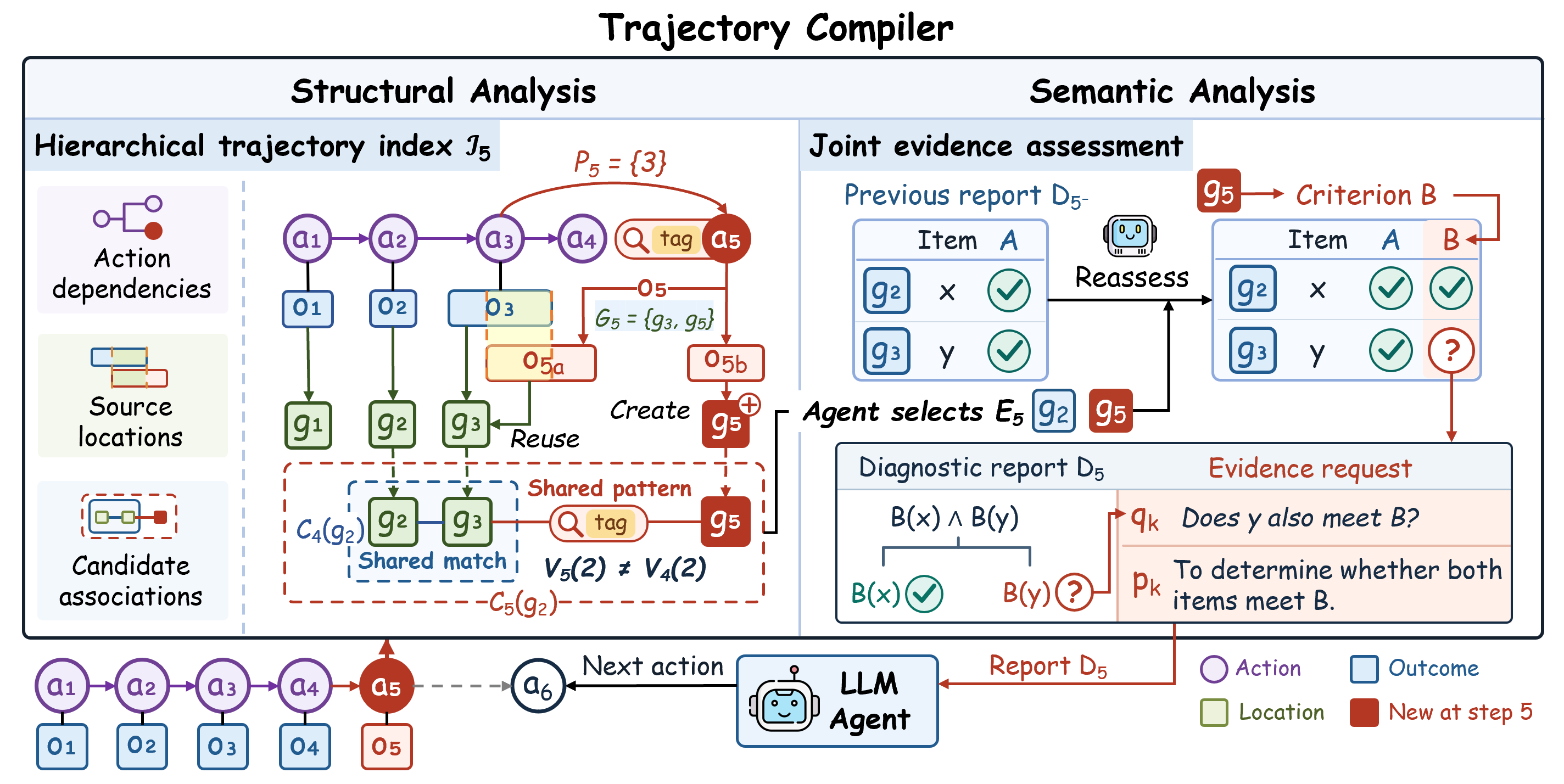}
    \caption{Trajectory compilation at step~5. Structural analysis links $g_5$ to $g_2$ via $g_3$. Using the selected evidence $E_5$ and prior report $D_{5^-}$, semantic analysis confirms $B(x)$ and requests a check of $B(y)$ to resolve $B(x)\land B(y)$.}
    \label{fig:overview}
\end{figure*}

\subsection{Overview}
\label{sec:tc_overview}

Figure~\ref{fig:overview} shows how \textbf{TraCo} implements $\operatorname{Recognize}(T,H_t)$.
As tool results arrive, \emph{structural analysis} maintains a hierarchical index $\mathcal{I}_t$ linking new findings to earlier ones.
The agent can consult this index when selecting evidence $E_t$ for \emph{semantic analysis}.
An LLM examines $E_t$ alongside the previous report $D_{t^-}$, if available, to determine what to verify and why.
The resulting diagnostic report $D_t$ conveys the recognized needs $\mathcal{N}_t^{\mathrm{rec}}$ and guides the agent in choosing its next action $a_{t+1}$.

A finding can warrant reexamination even when it remains correct.
In Figure~\ref{fig:motivation}, the count of six mentions is accurate.
The passage about ownership undermines the assumption that each mention describes Tye passing through the club.

\subsection{Structural Analysis}
\label{sec:structural_analysis}

When action $a_t$ builds on an earlier result $o_i$~\citep{xiong2021mdr}, it depends on $a_i$~\citep{sang2026searchatlas}.
Yet $o_t$ can change how the agent interprets a finding from an independent search branch.
Tracing only the predecessors of $a_t$ would miss this link.
We therefore track action dependencies separately from the associations among search findings.

Each source location keeps its unique identifier $g$ across visits.
For each retained step $i\leq t$, $P_i$ contains the indices of the inferred predecessors of $a_i$, and $G_i$ contains the location identifiers observed in $o_i$.
For $g\in G_i$, the candidate group $C_t(g)$ contains $g$ and the identifiers of other locations whose findings may warrant joint examination with those at $g$.
The index $\mathcal{I}_t$ maps $i$ to its current view
\begin{equation}
    V_t(i)=
    \bigl(P_i,\{(g,C_t(g))\mid g\in G_i\}\bigr).
    \label{eq:trajectory_view}
\end{equation}
Once step $i$ is recorded, $P_i$ and $G_i$ remain fixed, but changes in $C_t(g)$ can update the current view $V_t(i)$ without altering the original record.

\paragraph{Action Dependencies.}
For each retained step $(a_t,o_t)$, we infer $P_t$ from earlier results in $H_{t-1}$.
We check whether $a_t$ explicitly references an earlier result or reuses a term from it that is absent from the task $T$.
We also match source spans in $o_t$ to overlapping or nearby spans in earlier results.
If none of these matches links the current step to an existing search branch, we start a new branch.
Otherwise, we rank matches by type and, for reused terms, by term length.
We then trace up to five top-ranked matches back to their originating actions.
Let $\widehat{P}_t$ be the set of their indices in $\mathcal{I}_{t-1}$, omitting actions absent from the index.
We define the set of direct predecessor indices for action $a_t$ as
\begin{equation}
    P_t =
    \begin{cases}
        \varnothing & \text{for a new branch},\\
        \widehat{P}_t & \text{if continuing with } \widehat{P}_t \neq \varnothing,\\
        \{i_{\mathrm{last}}\} & \text{otherwise},
    \end{cases}
    \label{eq:action_dependencies}
\end{equation}
where $i_{\mathrm{last}}$ indexes the last retained step before $t$.

\paragraph{Source Locations.}
We represent the source of a finding by a span.
In a fixed document, different searches may retrieve overlapping text spans.
To identify revisits, we compare the character span $s$ of each eligible hit in $o_t$ with the current spans $s_g$ of indexed locations in order of creation.\footnote{We index hits of up to 400 characters. If a read yields no eligible hits, we use the identifiers of indexed locations that overlap the read window or lie fewer than 50 characters away.}
We reuse the first identifier $g$ for which $s$ and $s_g$ satisfy the intersection-over-union (IoU) criterion
\begin{equation}
    \operatorname{IoU}(s,s_g)
    = \frac{|s \cap s_g|}{|s \cup s_g|} \geq 0.5
    \label{eq:location_match}
\end{equation}
and update $s_g \leftarrow s_g \cup s$.
Otherwise, we assign a new identifier $g$ and initialize $s_g \leftarrow s$.
Each indexed finding retains its original span and originating action, even when multiple findings share a location.
In interactive environments such as ALFWorld, repeating an action can yield different observations as the state changes.
We therefore assign each interaction its own virtual span to keep observations from different steps separate.
The distinct identifiers obtained at step $t$ form $G_t$.

\paragraph{Candidate Associations.}
A finding at $g \in G_t$ may warrant reexamining an earlier finding from another search branch.
We therefore consider all indexed locations $G_{\leq t} = \bigcup_{i \leq t} G_i$, where $i$ ranges over retained steps.
Whenever a step adds a location or expands an indexed span, we sort all locations by span start and compare pairs at most 300 characters apart.
We link two such locations if they share a normalized match of at least three characters or the same nonempty search pattern.
For pairs within 150 characters, we also compare token sets extracted from each match and its surrounding text.
A Jaccard similarity of at least $0.25$ suffices to link such a pair.
We use union--find to recompute candidate groups from the resulting undirected links $L_t$ and reuse the previous groups between updates.
\begin{equation}
     C_t(g)=
     \begin{cases}
     \operatorname{CC}_g(G_{\le t},L_t)
         & \text{on update},\\
     C_{t-1}(g)
         & \text{otherwise}.
     \end{cases}
     \label{eq:candidate_associations}
\end{equation}
Here, $\operatorname{CC}_g$ denotes the connected component containing $g$, so even indirectly linked locations become candidates for joint examination.
Because observations have no shared document offsets, we space virtual spans beyond the comparison window.
Thus, $C_t(g)=\{g\}$ for each virtual location.

In Figure~\ref{fig:overview}, step~2 retrieves a finding at $g_2$.
The action $a_5$ revisits $g_3$ and discovers $g_5$, yielding $G_5=\{g_3,g_5\}$.
Since $g_3 \in C_4(g_2)$, linking $g_3$ to $g_5$ brings $g_5$ into $C_5(g_2)$ even though $g_2 \notin G_5$.
Thus, $V_5(2) \neq V_4(2)$, and the agent can now select the findings at $g_2$ and $g_5$ for joint semantic analysis.

\begin{table*}[t]
    \centering
    \begingroup
    \definecolor{mtLine}{HTML}{BDC4C8}
    \definecolor{mtMint}{HTML}{E3F3EF}
    \definecolor{mtGain}{HTML}{006B52}
    \definecolor{mtGray}{HTML}{4B555C}
    \definecolor{mtBand}{HTML}{F4F5F6}
    \newcommand{\mtPair}[3]{%
      \makebox[17.95pt][r]{#1}\kern1pt%
      \makebox[16.1pt][l]{\textcolor{#3}{\fontsize{6}{7}\selectfont #2}}}
    \newcommand{\mtG}[2]{\mtPair{#1}{#2}{mtGain}}
    \newcommand{\mtO}[2]{\mtPair{#1}{#2}{mtGray}}
    \newcommand{\mtWin}[1]{\textcolor{mtGain}{\bfseries #1}}
    \newcommand{\mtOther}[1]{\textcolor{mtGray}{#1}}
    \newcommand{\mtStack}[2]{%
      \raisebox{3.1pt}[10.6pt][7.9pt]{\makebox[0pt][c]{#1}}%
      \raisebox{-5.4pt}[0pt][0pt]{\makebox[0pt][c]{\fontsize{7}{7}\selectfont #2}}}
    \newcommand{\mtBest}[3][.93]{%
      \makebox[17.95pt][r]{#2}\kern.98pt%
      \makebox[13pt][l]{\scalebox{#1}[1]{\fontsize{6}{7}\selectfont #3}}}
    \newcommand{\mtMain}[3][.93]{\makebox[36pt][l]{\hspace{.55pt}\mtBest[#1]{#2}{#3}}}
    \newcommand{\mtSide}[2]{\makebox[31.5pt][l]{\hspace{-.8pt}\mtBest{#1}{#2}}}
    \setlength{\tabcolsep}{0pt}
    \setlength{\aboverulesep}{0pt}
    \setlength{\belowrulesep}{0pt}
    \renewcommand{\arraystretch}{1}
    \fontsize{8}{11.4}\selectfont
    \resizebox{\linewidth}{!}{%
    \begin{tabular}{w{l}{49pt}*{2}{w{c}{36pt}w{c}{31.5pt}}!{\color{mtLine}\vrule width .36pt}*{2}{w{c}{36pt}w{c}{31.5pt}}!{\color{mtLine}\vrule width .36pt}*{2}{w{c}{36pt}w{c}{31.5pt}}}
        \toprule
         & \multicolumn{4}{c}{\textbf{LooGLE}}
         & \multicolumn{4}{c}{\textbf{LoCoMo}}
         & \multicolumn{4}{c}{\textbf{ALFWorld}} \\
        \cmidrule(l{1.5pt}r{1.5pt}){2-5}\cmidrule(l{1.5pt}r{1.5pt}){6-9}\cmidrule(l{1.5pt}r{1.5pt}){10-13}
        {\fontsize{6.0}{7}\selectfont $\Delta$ = TraCo \textminus{} baseline}
         & \multicolumn{2}{c}{Flash} & \multicolumn{2}{c}{GLM}
         & \multicolumn{2}{c}{Flash} & \multicolumn{2}{c}{GLM}
         & \multicolumn{2}{c}{Flash} & \multicolumn{2}{c}{GLM} \\
        \cmidrule(l{1.5pt}r{1.5pt}){2-3}\cmidrule(l{1.5pt}r{1.5pt}){4-5}\cmidrule(l{1.5pt}r{1.5pt}){6-7}\cmidrule(l{1.5pt}r{1.5pt}){8-9}\cmidrule(l{1.5pt}r{1.5pt}){10-11}\cmidrule(l{1.5pt}r{1.5pt}){12-13}
        \textbf{Method} & \makebox[17.95pt][c]{Acc.$\uparrow$}\kern1.12pt\makebox[16.9pt][c]{\textcolor{mtGain}{$\Delta$}} & Soft$\uparrow$ & \makebox[17.95pt][c]{Acc.$\uparrow$}\kern1.12pt\makebox[16.9pt][c]{\textcolor{mtGain}{$\Delta$}} & Soft$\uparrow$ & \makebox[17.95pt][c]{Acc.$\uparrow$}\kern1.12pt\makebox[16.9pt][c]{\textcolor{mtGain}{$\Delta$}} & Soft$\uparrow$ & \makebox[17.95pt][c]{Acc.$\uparrow$}\kern1.12pt\makebox[16.9pt][c]{\textcolor{mtGain}{$\Delta$}} & Soft$\uparrow$ & \makebox[17.95pt][c]{SR$\uparrow$}\kern1.12pt\makebox[16.9pt][c]{\textcolor{mtGain}{$\Delta$}} & Steps$\downarrow$ & \makebox[17.95pt][c]{SR$\uparrow$}\kern1.12pt\makebox[16.9pt][c]{\textcolor{mtGain}{$\Delta$}} & Steps$\downarrow$ \\
        \midrule
        \arrayrulecolor{mtLine}
        Vanilla
         & \mtG{37.87}{+34.88} & 45.05 & \mtG{59.58}{+12.35} & 74.66
         & \mtG{74.03}{+12.92} & 85.97 & \mtG{77.34}{+2.47} & \textbf{89.42}
         & \mtG{12.69}{+79.85} & 44.95 & \mtG{14.18}{+73.88} & 44.22 \\
        \rowcolor{mtBand}
        RAG
         & \mtG{28.07}{+44.68} & 36.33 & \mtG{44.87}{+27.06} & 62.94
         & \mtG{65.06}{+21.89} & 80.91 & \mtG{67.66}{+12.15} & 81.49
         & \mtG{58.96}{+33.58} & 31.04 & \mtG{36.57}{+51.49} & 37.17 \\
        \specialrule{.32pt}{0pt}{0pt}
        StructRAG
         & \mtG{43.78}{+28.97} & 52.95 & \mtG{62.85}{+9.08} & 68.76
         & \mtG{57.40}{+29.55} & 69.48 & \mtG{64.48}{+15.33} & 70.65
         & \makebox[17.95pt][c]{--}\makebox[17.10pt]{} & -- & \makebox[17.95pt][c]{--}\makebox[17.10pt]{} & -- \\
        \rowcolor{mtBand}
        CoC
         & \mtG{64.76}{+7.99} & 74.57 & \mtG{62.22}{+9.71} & 73.93
         & \mtG{\underline{81.10}}{+5.85} & \underline{90.06} & \mtG{\underline{78.57}}{+1.24} & 86.36
         & \makebox[17.95pt][c]{--}\makebox[17.10pt]{} & -- & \makebox[17.95pt][c]{--}\makebox[17.10pt]{} & -- \\
        \specialrule{.32pt}{0pt}{0pt}
        ReAct
         & \mtG{57.77}{+14.98} & 71.75 & \mtG{55.77}{+16.16} & 59.13
         & \mtG{72.27}{+14.68} & 85.58 & \mtG{57.08}{+22.73} & 72.21
         & \mtG{81.34}{+11.20} & 26.53 & \mtG{16.42}{+71.64} & 42.99 \\
        \rowcolor{mtBand}
        DCI
         & \mtG{63.03}{+9.72} & 69.66 & \mtG{\underline{69.85}}{+2.08} & \underline{79.02}
         & \mtG{79.94}{+7.01} & 89.42 & \mtG{77.08}{+2.73} & 87.27
         & \mtG{82.09}{+10.45} & 26.83 & \mtG{72.39}{+15.67} & 31.57 \\
        \specialrule{.32pt}{0pt}{0pt}
        MemoryOS
         & \mtG{35.51}{+37.24} & 50.41 & \mtG{35.06}{+36.87} & 49.23
         & \mtG{21.75}{+65.20} & 30.39 & \mtG{37.73}{+42.08} & 47.34
         & \mtG{66.42}{+26.12} & 29.16 & \mtG{\underline{77.61}}{+10.45} & \textbf{21.76} \\
        \rowcolor{mtBand}
        A-MEM
         & \mtG{46.41}{+26.34} & 58.58 & \mtG{45.50}{+26.43} & 60.13
         & \mtG{41.82}{+45.13} & 55.52 & \mtG{48.05}{+31.76} & 60.52
         & \mtG{62.69}{+29.85} & 30.31 & \mtG{68.66}{+19.40} & 27.09 \\
        \specialrule{.32pt}{0pt}{0pt}
        ReSum
         & \mtG{\underline{68.48}}{+4.27} & \underline{76.48} & \mtG{60.31}{+11.62} & 69.03
         & \mtG{80.52}{+6.43} & 89.81 & \mtG{70.26}{+9.55} & 78.77
         & \mtG{\underline{82.84}}{+9.70} & 24.90 & \mtG{16.42}{+71.64} & 42.99 \\
        \rowcolor{mtBand}
        HiAgent
         & \mtG{61.31}{+11.44} & 72.93 & \mtG{65.49}{+6.44} & 75.93
         & \mtG{77.14}{+9.81} & 87.34 & \mtG{72.92}{+6.89} & 86.23
         & \mtG{79.85}{+12.69} & \textbf{21.76} & \mtG{47.01}{+41.05} & 34.27 \\
        IterResearch
         & \mtG{65.12}{+7.63} & 75.48 & \mtG{64.67}{+7.26} & 74.57
         & \mtG{78.51}{+8.44} & 87.79 & \mtG{75.65}{+4.16} & 84.61
         & \mtG{71.64}{+20.90} & 26.43 & \mtG{75.37}{+12.69} & \underline{23.28} \\
        \arrayrulecolor{black}\midrule
        \rowcolor{mtMint}
        \makebox[46pt][c]{\mtStack{\textbf{TraCo (ours)}}{\itshape $\Delta$ vs.\ best}}
         & \mtMain{\textbf{72.75}}{\mtWin{+4.27}} & \mtSide{\textbf{78.29}}{\mtWin{+1.81}} & \mtMain{\textbf{71.93}}{\mtWin{+2.08}} & \mtSide{\textbf{79.75}}{\mtWin{+0.73}}
         & \mtMain{\textbf{86.95}}{\mtWin{+5.85}} & \mtSide{\textbf{92.40}}{\mtWin{+2.34}} & \mtMain{\textbf{79.81}}{\mtWin{+1.24}} & \mtSide{\underline{89.29}}{\mtOther{\textminus{}0.13}}
         & \mtMain{\textbf{92.54}}{\mtWin{+9.70}} & \mtSide{\underline{22.57}}{\mtOther{+0.81}} & \mtMain[.83]{\textbf{88.06}}{\mtWin{+10.45}} & \mtSide{25.28}{\mtOther{+3.52}} \\
        \bottomrule
    \end{tabular}%
    }
    \endgroup
    \caption{Main results with DeepSeek Flash and GLM-4.7. \textbf{Bold} marks the best score, \underline{underlining} the second best. Soft denotes soft accuracy. In baseline rows, $\Delta$ is TraCo minus the listed method for Acc.\ or SR. The TraCo row uses the best baseline per column. Units are percentage points or steps. Green marks gains, including fewer steps. Dashes mean \emph{not applicable}. StructRAG and CoC require fixed texts in our setup and do not apply to ALFWorld.}
    \label{tab:main_results}
\end{table*}

\subsection{Semantic Analysis}
\label{sec:semantic_analysis}

The agent can use $I_t$ to inspect findings at locations in $C_t(g)$ before selecting evidence $E_t$.
A single submission can draw on multiple groups.
In ALFWorld, this lets the analyzer examine observations from different steps together even though each virtual location forms its own group.
Whenever the agent submits $E_t$, we prompt an LLM to update the diagnostic report for the current task $T$.
\begin{equation}
    D_t = \operatorname{SemanticAnalysis}(T,E_t,D_{t^-}).
    \label{eq:semantic_analysis}
\end{equation}
On the first submission, $D_{t^-}$ is empty, so the analyzer draws initial conclusions from $E_t$ and records their supporting evidence.
On later submissions, it reassesses affected conclusions.
For each recognized need $n_k\in\mathcal{N}_t^{\mathrm{rec}}$, the report specifies the question $q_k$ and the purpose $p_k$ of asking it.

\paragraph{Connecting Evidence to Conclusions.}
We ask the analyzer to relate $E_t$ to events, explanations, counts, or relationships in $D_{t^-}$ and identify prior conclusions that $E_t$ could strengthen, qualify, or overturn.
If the analyzer finds no such link, it records the evidence $E_t$ as a separate clue.

Combined evidence can also suggest a new conclusion.
In Figure~\ref{fig:overview}, $D_{5^-}$ confirms that $x$ and $y$ meet criterion $A$.
The finding at $g_5$ reveals that criterion $B$ also applies, so the analyzer tests whether both $x$ and $y$ meet $B$, i.e., $B(x)\land B(y)$.

\paragraph{Reassessing Conclusions.}
For each affected conclusion, the analyzer reassesses the claims it depends on using $E_t$ and the evidence recorded in $D_{t^-}$.
It determines which claims remain supported, which are ruled out, and which require further evidence, revising the conclusion accordingly.
It formulates a question $q_k$ about an unresolved claim only if settling it could affect the agent's answer or next action.
The purpose $p_k$ identifies the conclusion or decision the answer would inform.

In our example, the analyzer checks the finding at $g_2$ from $E_5$ and the one at $g_3$ from $D_{5^-}$ against criterion $B$.
This confirms $B(x)$ but leaves $B(y)$ unresolved.
Had the evidence instead ruled out $B(x)$, the joint claim would already be false.
The question of whether $y$ meets $B$ would remain open, but its answer could no longer affect the conclusion.
With $B(x)$ confirmed, however, $B(y)$ alone determines whether the joint claim holds.
\begin{equation}
    B(x) \;\Rightarrow\; \bigl((B(x) \land B(y)) \Leftrightarrow B(y)\bigr).
    \label{eq:decisive_claim}
\end{equation}
The resulting question $q_k$ is ``Does $y$ also meet $B$?''
Its purpose $p_k$ is to determine whether both items meet $B$.
This need emerges at step~5 because the finding at $g_5$ first reveals that task $T$ requires checking both items against criterion $B$.

\paragraph{Generating Evidence Requests.}
Each report $D_t$ includes an \emph{exploration hint} suggesting what to revisit or seek next and why.
It may also include a single \emph{evidence request} covering one or more recognized needs.
The request specifies each pair $(q_k,p_k)$ and describes evidence that could support, qualify, or overturn the conclusion under review.

In document search, we prompt the agent to prioritize the request when present and otherwise follow the hint.
The agent uses $D_t$ to choose $a_{t+1}$, such as revisiting an indexed location or starting a new search.
TraCo updates the index with $(a_{t+1},o_{t+1})$.
At the next submission, the analyzer uses $D_t$ and new evidence to report which questions are resolved and which now warrant inquiry.

\section{Experiments}
\label{sec:experiments}

\subsection{Experimental Setup}
\label{sec:setup}

\paragraph{Benchmarks.}
Our question answering (QA) evaluation covers 1101 long-dependency questions from LooGLE \citep{li2024loogle} and 1540 conversational questions from categories 1--4 of LoCoMo \citep{maharana2024locomo}.
In both settings, questions and sources remain fixed.
For interactive decision-making, we use 134 household tasks from the unseen split of ALFWorld \citep{shridhar2021alfworld}, where actions can change the environment.

\paragraph{Models and Implementation.}
Our agent backbones are \texttt{DeepSeek Flash} \citep{deepseek2026flash} and \texttt{GLM-4.7} \citep{zai2025glm47}.
We use DCI-Agent-Lite \citep{li2026dci} for QA and adapt its terminal interface for ALFWorld.
TraCo updates the index as tools return results.
When the agent submits selected evidence, a separate LLM call updates the report before the agent chooses its next action.

\paragraph{Baselines.}
Alongside direct prediction (Vanilla) and retrieval-augmented generation (RAG) \citep{lewis2020rag}, we compare four families of methods.
StructRAG \citep{ecm-structrag} and CoC \citep{zhuang2025agenticlu} decompose or clarify questions.
ReAct \citep{yao2023react} and DCI \citep{li2026dci} use action feedback to guide search.
MemoryOS \citep{kang2025memoryos} organizes memories hierarchically, while A-MEM \citep{ecm-amem} links related memories.
ReSum \citep{ecm-resum}, HiAgent \citep{ecm-hiagent}, and IterResearch \citep{ecm-iterresearch} manage context through summaries of interactions, summaries of subgoals, and evolving reports.

\begin{figure}[t]
    \centering
    \includegraphics[width=\columnwidth]{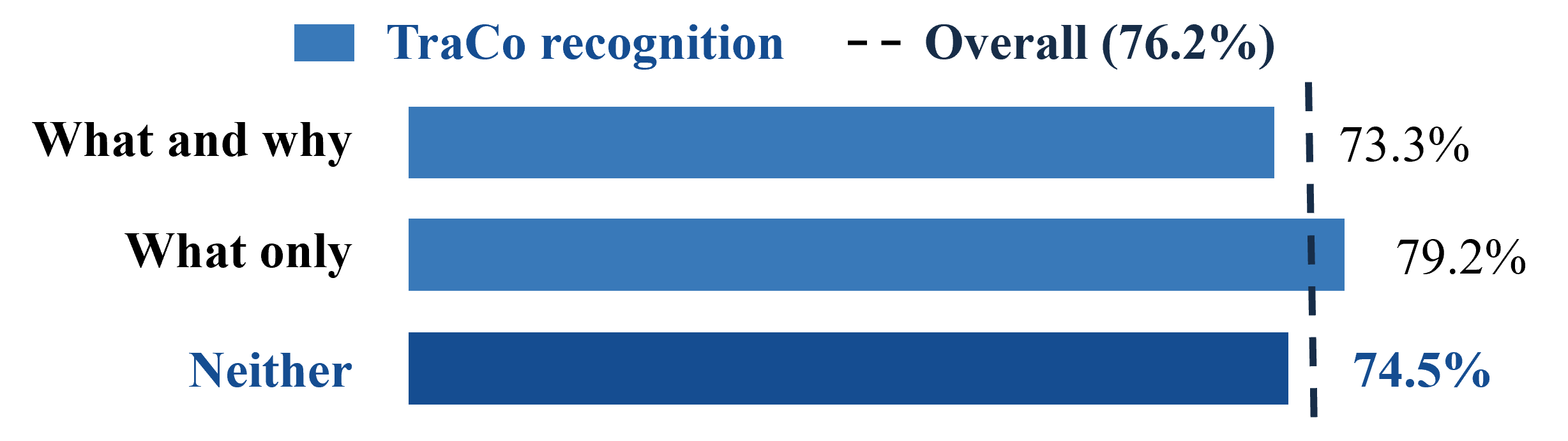}
    \caption{TraCo's recognition rate on LoCoMo with Flash.
    Bars group updates with an emerging need by what the agent's records specified before diagnosis.}
    \label{fig:tc-recognition}
\end{figure}

\paragraph{Evaluation Metrics.}
We use \texttt{DeepSeek-V4-Pro} \citep{deepseek2026v4} to compare QA predictions with reference answers and label them fully correct, partially correct, or incorrect.
Our primary metric, accuracy (Acc.), counts only fully correct answers.
Soft Acc. also gives full credit to partially correct answers.
On a stratified sample, human and automatic grades agreed in 87.5\% of cases (Cohen's $\kappa=0.812$, Appendix~\ref{app:traco-g1}).
On ALFWorld, we report the percentage of episodes in which the environment confirms success within 50 actions (SR, primary) and the mean number of actions per episode (Steps), including failed episodes.

\subsection{Main Results}
\label{sec:main_results}

\paragraph{Overall performance.}
TraCo ranks first on the primary metric in all six settings (Table~\ref{tab:main_results}).
The closest competitors span all four baseline families.
TraCo's accuracy gains over the strongest baseline in each QA setting range from 1.24 to 5.85 percentage points.
On ALFWorld, success rates rise by 9.70 points over ReSum with Flash and 10.45 over MemoryOS with GLM.
The gains extend from QA, where new evidence can change how agents interpret a fixed text, to ALFWorld, where actions can change whether earlier observations still hold.

\paragraph{Full and partial correctness.}
For both metrics, we use the baseline with the highest Acc. in each QA setting as our reference.
TraCo produces more fully correct answers and fewer incorrect ones in all four settings.
On LooGLE with both backbones and on LoCoMo with Flash, TraCo's lead more than doubles when only fully correct answers count.
In these three settings, the share of partially correct answers (Soft Acc. minus Acc.) is 1.35-3.51 percentage points (pp) lower with TraCo.
On LoCoMo with GLM, TraCo has a smaller share of incorrect answers than CoC ($-2.93$ pp) but a larger share of partially correct answers ($+1.69$ pp).

\begin{figure}[t]
  \centering
  \includegraphics[width=\columnwidth]{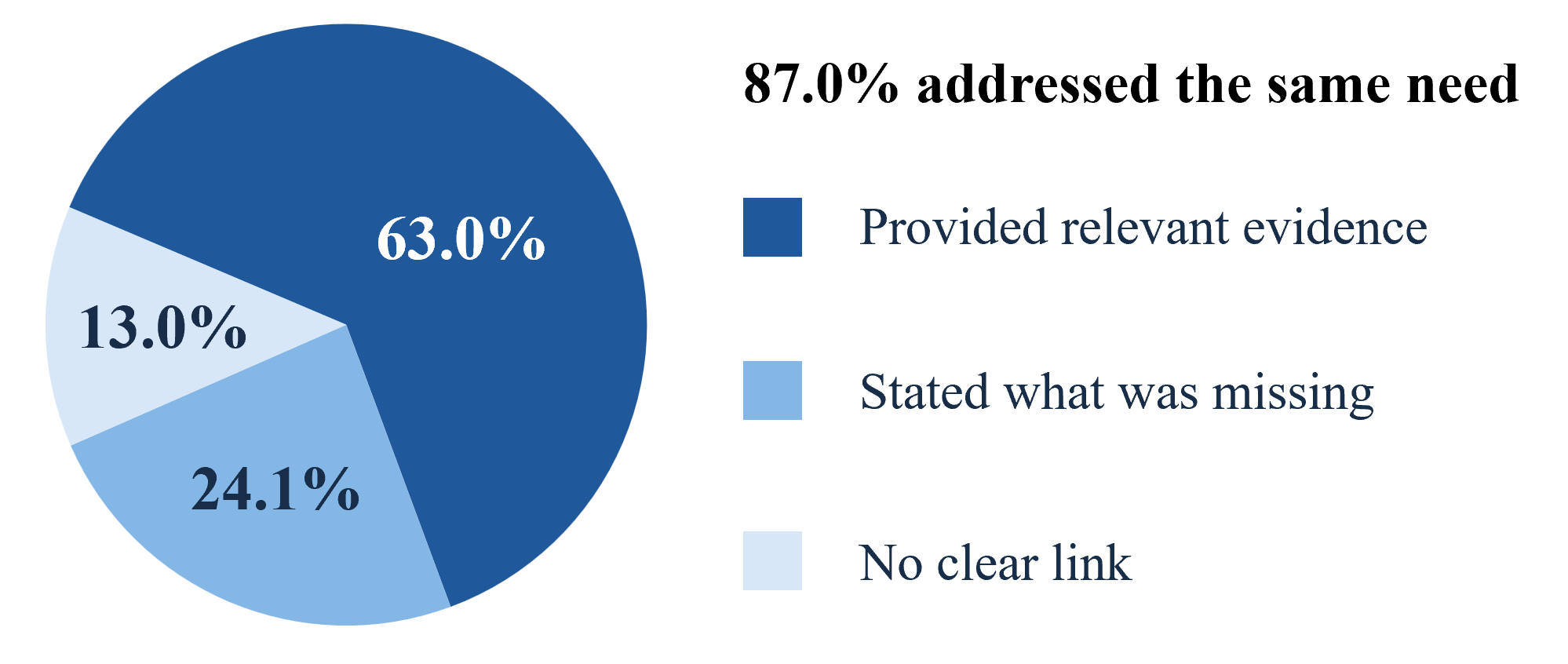}
  \caption{The next evidence record after TraCo recognized a previously implicit need on LoCoMo with Flash.}
  \label{fig:tc-followup}
\end{figure}

\paragraph{Task success and environment steps.}
On ALFWorld, gathering the evidence requested by TraCo may require additional actions.
Yet TraCo achieves higher success rates and lower mean step counts than eight of nine baselines with Flash and seven of nine with GLM.
Against the strongest baselines by success rate, TraCo averages $2.33$ fewer steps per episode than ReSum with Flash but $3.52$ more than MemoryOS with GLM.
Within the DCI framework, adding TraCo improves both metrics with Flash ($+10.45$~pp, $-4.26$ steps) and GLM ($+15.67$~pp, $-6.29$ steps).
In both QA and ALFWorld, TraCo issues evidence requests before the agent chooses its next action.
A request can thus redirect the next action without counting as an environment step.

\subsection{Information Need Recognition}
\label{sec:need-recognition}

\paragraph{Recognition before action.}
Can TraCo identify emerging information needs before the agent takes its next action?
Prior work uses LLMs to assess whether the available evidence suffices to answer a question~\citep{joren2025sufficient} and to identify missing information~\citep{wang2025migres,li2026s2g}.
In Section~\ref{sec:intro}, we inferred needs from agents' search actions.
Here we asked DeepSeek-V4-Pro to annotate emerging needs at each update in LoCoMo trajectories collected with Flash.
The judge saw only the original question $T$ and the evidence records submitted through update $t$.
It marked a need as emerging if the latest evidence warranted asking a new question or materially changed the purpose of revisiting an existing one.
We denote this annotated set by $\widehat{\Delta}_t$, our estimate of $\Delta^+\mathcal{N}_t^{\mathrm{war}}$.

\begin{figure}[t]
  \centering
  \includegraphics[width=\columnwidth]{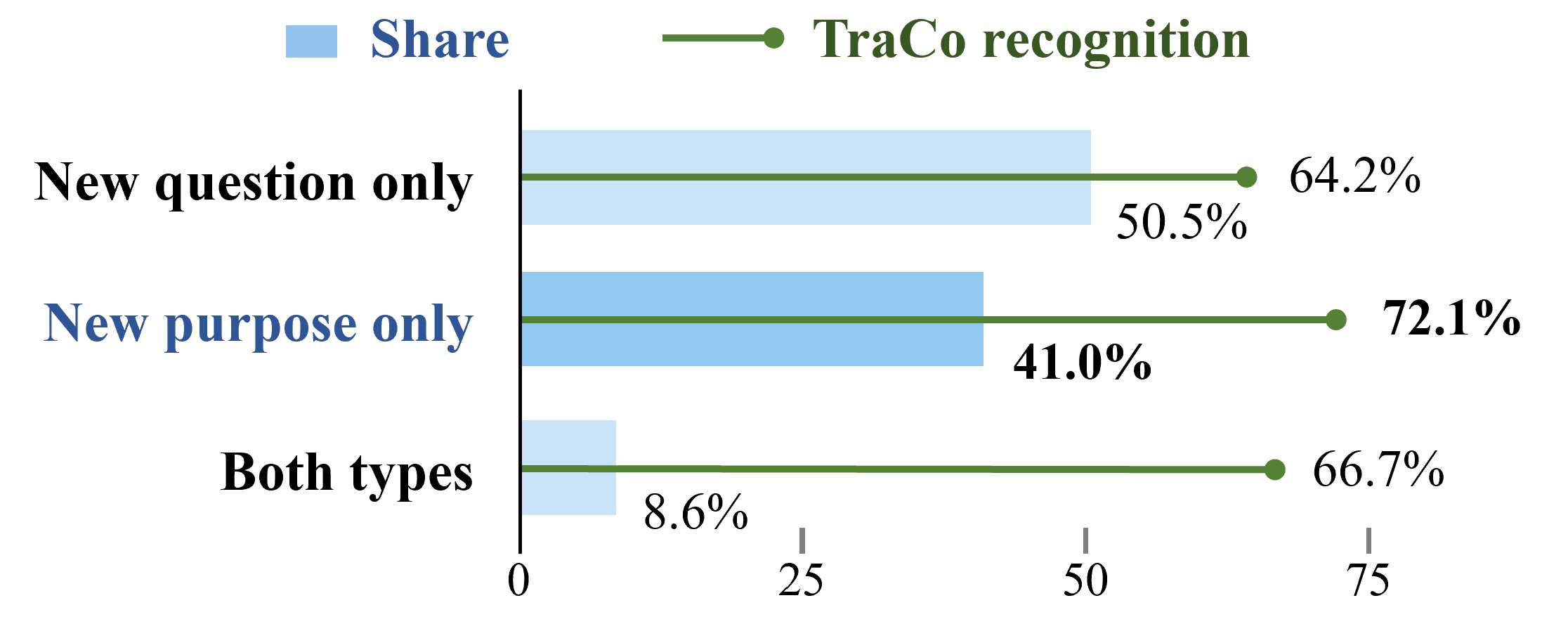}
  \caption{Emerging needs after the first report on LoCoMo with Flash. Bars show each category's share of updates with an emerging need. Dots show how often TraCo recognized at least one need in that category.}
  \label{fig:tc-reasons}
\end{figure}

Formal requests may address emerging or persisting needs.
Let $\widehat{\mathcal N}_{t,M}^{\mathrm{rec}}$ denote the question--purpose pairs in method $M$'s request at update $t$.
An exploration hint alone leaves this set empty.

At each update, the judge matched anonymized requests against the frozen annotations.
Both question and purpose must match the same annotated need semantically.
Among updates with an annotated emerging need, the \emph{recognition rate} is the fraction with at least one semantic match.
\begin{equation}
\label{eq:tc-recognition}
\operatorname{Rec}(M)=
\Pr\bigl(
\widehat{\mathcal N}_{t,M}^{\mathrm{rec}}
\cap\widehat{\Delta}_t\ne\varnothing
\bigm|\widehat{\Delta}_t\ne\varnothing
\bigr).
\end{equation}
Human reviewers accepted 81.3\% of need judgments and 89.4\% of matching decisions (Appendix~\ref{app:traco-g2}).
Does TraCo merely repeat the agent's proposed checks?
Recognition reaches 76.2\% overall and 74.5\% even when the submitted records specify neither what to check nor why (Figure~\ref{fig:tc-recognition}).

\paragraph{From requests to evidence.}
When TraCo identifies a check the agent has not explicitly proposed, does the agent follow up on it?
We examined the next evidence record when available.
An exploratory LLM review found that 87.0\% of these records addressed the requested check (Figure~\ref{fig:tc-followup}).
The agent either supplied relevant evidence or specified what it still could not verify.
These findings suggest that TraCo's evidence requests can guide how agents assess evidence even when the underlying information need remains unresolved.

\begin{table}[t]
    \centering
    \begingroup
    \definecolor{TCTint}{HTML}{E5F4EF}
    \definecolor{TCGain}{HTML}{006B57}
    \definecolor{TCLoss}{HTML}{A44219}
    \definecolor{TCMuted}{HTML}{405770}
    \newcommand{\tcResult}[2]{#1\kern1.7pt\makebox[16pt][l]{%
      \fontsize{7}{8}\selectfont #2}}
    \newcommand{\tcReq}[2]{\tcResult{#1}{\textcolor{TCMuted}{#2}}}
    \newcommand{\tcGain}[2]{\tcResult{\textbf{#1}}{\textcolor{TCGain}{\bfseries #2}}}
    \newcommand{\tcLoss}[2]{\tcResult{#1}{\textcolor{TCLoss}{\bfseries #2}}}
    \setlength{\tabcolsep}{0pt}
    \setlength{\aboverulesep}{1.7pt}
    \setlength{\belowrulesep}{1.7pt}
    \fontsize{8}{12}\selectfont
    \begin{tabular*}{\linewidth}{@{\extracolsep{\fill}}%
      w{l}{.122\linewidth}w{c}{.143\linewidth}%
      w{c}{.174\linewidth}w{c}{.221\linewidth}%
      w{c}{.149\linewidth}w{c}{.191\linewidth}}
        \toprule
         & & \multicolumn{2}{c}{\textbf{Request rate (\%)}} & \multicolumn{2}{c}{\textbf{Recognition (\%)}} \\
        \cmidrule(l{2pt}r{2pt}){3-4}\cmidrule(l{2pt}r{2pt}){5-6}
        Report & Method & New need & No new need & All & Both request \\
        \midrule
        \multirow{2}{*}{First} & LLM
         & \tcResult{88.8}{} & \tcResult{59.8}{} & \tcResult{76.9}{} & \tcResult{\textbf{87.3}}{} \\
         & \cellcolor{TCTint}TraCo
         & \cellcolor{TCTint}\tcReq{97.0}{+8.2} & \cellcolor{TCTint}\tcReq{81.0}{+21.2} & \cellcolor{TCTint}\tcGain{82.8}{+5.9} & \cellcolor{TCTint}\tcLoss{85.6}{\textminus{}1.7} \\
        \midrule
        \multirow{2}{*}{Later} & LLM
         & \tcResult{84.8}{} & \tcResult{49.0}{} & \tcResult{63.8}{} & \tcResult{73.8}{} \\
         & \cellcolor{TCTint}TraCo
         & \cellcolor{TCTint}\tcReq{90.5}{+5.7} & \cellcolor{TCTint}\tcReq{50.2}{+1.2} & \cellcolor{TCTint}\tcGain{67.6}{+3.8} & \cellcolor{TCTint}\tcGain{78.6}{+4.8} \\
        \bottomrule
    \end{tabular*}
    \endgroup
    \caption{LoCoMo with Flash. LLM uses the question and evidence records. Recognition covers all updates with an emerging need or the subset where both methods requested evidence. Signed values give TraCo minus LLM in percentage points using the displayed scores.}
    \label{tab:tc-llm}
\end{table}

\paragraph{A new purpose for revisiting a question.}
Among LoCoMo updates with a prior report and an annotated emerging need, 41.0\% involved only a new purpose for an existing question (Figure~\ref{fig:tc-reasons}).
TraCo identified both the question and its new purpose in 72.1\% of these updates.
Dave's May~1 message established only that his shop was already open, so TraCo sought the opening date.
On May~16, he said he had opened it ``last week,'' implying a date after May~1.
TraCo still sought the date but now requested intervening messages to reconcile the accounts.
This example and the \textit{Continue} cases on LooGLE show how a stable search target can mask a new information need.

\paragraph{What does trajectory compilation add?}
We evaluate both TraCo and Flash alone on the same recorded LoCoMo trajectories.
For TraCo, we use the report generated during the interaction.
At each update, Flash alone generates a fresh report offline from the original question and all evidence records submitted so far, without access to TraCo's reports.
TraCo improves recognition by 5.9 pp initially and 3.8 pp at later updates (Table~\ref{tab:tc-llm}).
TraCo also requests evidence more often.
At later updates, the request rate gap is 5.7 pp with an annotated emerging need and 1.2 pp without one.
To see whether request frequency alone explains the gains, we compare updates where both methods request evidence.
Recognition rates are comparable initially, but TraCo leads at later updates (78.6\% vs.\ 73.8\%).
This suggests that TraCo can help agents recognize emerging needs as evidence accumulates.

\begin{table}[t]
    \centering
    \begingroup
    \definecolor{tcStructure}{HTML}{215689}
    \definecolor{tcSemantics}{HTML}{006B57}
    \definecolor{tcOff}{HTML}{687689}
    \definecolor{tcTint}{HTML}{E5F4EF}
    \definecolor{tcSep}{HTML}{ACBACA}
    \newcommand{\tcUp}[1]{\textcolor{tcStructure}{#1}}
    \newcommand{\tcDown}[1]{\textcolor{tcSemantics}{#1}}
    \newcommand{\tcNo}{\textcolor{tcOff}{$\times$}}
    \newcommand{\tcScore}[3]{%
      #1\kern.9pt\makebox[15.7pt][l]{%
        \if\relax\detokenize{#2}\relax
          \fontsize{6.6}{8}\selectfont\tcDown{#3}%
        \else
          \if\relax\detokenize{#3}\relax
            \fontsize{6.6}{8}\selectfont\tcUp{#2}%
          \else
            \rlap{\raisebox{3.7pt}[0pt][0pt]{\fontsize{6}{6}\selectfont\tcUp{#2}}}%
            \raisebox{-2.8pt}[0pt][0pt]{\fontsize{6}{6}\selectfont\tcDown{#3}}%
          \fi
        \fi}}
    \setlength{\tabcolsep}{0pt}
    \setlength{\aboverulesep}{1.6pt}
    \setlength{\belowrulesep}{1.6pt}
    \setlength{\arrayrulewidth}{.32pt}
    \fontsize{8}{14.8}\selectfont
    \begin{tabular*}{\columnwidth}{@{\extracolsep{\fill}}w{l}{.161\columnwidth}%
    !{\color{tcSep}\vrule width .33pt}%
    w{c}{.075\columnwidth}w{c}{.082\columnwidth}%
    !{\color{tcSep}\vrule width .33pt}%
    *{4}{w{c}{.169\columnwidth}}}
        \toprule
         & \multicolumn{2}{c!{\color{tcSep}\vrule width .33pt}}{\textbf{Analysis}} & \textbf{LooGLE} & \textbf{LoCoMo} &
         \multicolumn{2}{c}{\textbf{ALFWorld}} \\
        \cmidrule(l{1pt}r{1pt}){2-3}\cmidrule(l{1pt}r{1pt}){4-4}\cmidrule(l{1pt}r{1pt}){5-5}\cmidrule(l{1pt}r{1pt}){6-7}
        Variant & \tcUp{\textbf{Str.}} & \tcDown{\textbf{Sem.}} & Acc.$\uparrow$ & Acc.$\uparrow$ & SR$\uparrow$ & Steps$\downarrow$ \\
        \midrule
        Baseline & \tcNo & \tcNo &
        \tcScore{63.03}{}{} & \tcScore{79.94}{}{} & \tcScore{82.09}{}{} & \tcScore{26.83}{}{} \\
        Structural & \tcUp{$\checkmark$} & \tcNo &
        \tcScore{69.75}{+6.72}{} & \tcScore{\underline{83.51}}{+3.57}{} &
        \tcScore{\underline{88.81}}{+6.72}{} & \tcScore{\underline{24.87}}{\textminus{}1.96}{} \\
        Semantic & \tcNo & \tcDown{$\checkmark$} &
        \tcScore{\underline{70.66}}{}{+7.63} & \tcScore{82.86}{}{+2.92} &
        \tcScore{\underline{88.81}}{}{+6.72} & \tcScore{25.24}{}{\textminus{}1.59} \\
        \rowcolor{tcTint}
        \textbf{TraCo} & \tcUp{$\checkmark$} & \tcDown{$\checkmark$} &
        \tcScore{\textbf{72.75}}{+2.09}{+3.00} & \tcScore{\textbf{86.95}}{+4.09}{+3.44} &
        \tcScore{\textbf{92.54}}{+3.73}{+3.73} & \tcScore{\textbf{22.57}}{\textminus{}2.67}{\textminus{}2.30} \\
        \bottomrule
    \end{tabular*}
    \endgroup
    \caption{Ablation with Flash on DCI (Baseline). Changes (pp or steps) are relative to Baseline for each single component. For TraCo, superscripts compare with Semantic and subscripts with Structural. Underlines mark the best single-component scores.}
    \label{tab:tc-ablation}
\end{table}

\subsection{Ablation Study}
\label{sec:ablation}

How does full TraCo compare with each analysis alone?
With Flash, each component alone improves on DCI across all three benchmarks (Table~\ref{tab:tc-ablation}).
On LooGLE, semantic analysis is stronger on its own, yet adding the trajectory index raises accuracy by 2.09~pp.
On LoCoMo, structural analysis alone has a slight edge, and adding diagnostic reports raises accuracy by 3.44~pp.
On ALFWorld, both single-component variants achieve 88.81\% success.
Full TraCo reaches 92.54\% in fewer steps on average than either variant.
These results suggest that deciding which earlier findings to revisit and identifying what still needs verification are complementary capabilities.

\section{Related Work}
\label{sec:related-work}

\paragraph{Information Needs in Agentic Search.}
Information needs depend on purpose~\citep{derr1983conceptual} and can evolve during search~\citep{bates1989berrypicking}.
To guide retrieval~\citep{su2024dragin}, agents derive subquestions~\citep{press2023compositionality,ammann2025decomposition,qi2026qera} and evidence requirements~\citep{li2026eviseek} from the task or identify requirements the evidence leaves unmet~\citep{wang2025migres,li2026s2g,du2026memr3}.
Tracking unresolved needs~\citep{wei2026executionrag} guides query refinement, verification, and stopping~\citep{aghajani2025fairrag,pu2026beliefrag,wang2026harnesssearch}.
As needs evolve, agents reassign workers~\citep{wang2026antman} and revise plans based on proposed subquestions and their justifications~\citep{turali2026paninidr}.
We ask what constitutes a new need.
New evidence can change why the same fact warrants verification.
We therefore distinguish needs by what to verify and why, and test whether agents recognize a change in either the question or its purpose.

\paragraph{Evidence Tracking and Agent Memory.}
Agents manage context with linked memories~\citep{ecm-amem}, evolving reports~\citep{ecm-iterresearch}, or progress briefs~\citep{wan2026compass}.
Evidence informs navigation~\citep{xie2026docnavrag}, belief revision~\citep{abaskohi2026deeprewind}, and further search.
Verified facts~\citep{deng2026mera} and evidence gaps~\citep{li2026evimem} guide retrieval from indexed conversations.
Across trajectories, agents pool evidence for verification~\citep{zhang2026argus}.
Within a trajectory, searching to fill gaps in evolving conclusions improves accuracy~\citep{huang2026longharness}.
SearchAtlas traces how earlier findings inform later queries~\citep{sang2026searchatlas}.
Yet overlooked needs may never prompt a query~\citep{phukan2026blindtochange}.
We link findings across steps to recognize changes in information needs before the next action.

\paragraph{Compilation for LLM Agents.}
Compilation helps agents execute independent function calls in parallel~\citep{kim2024llmcompiler} and tailor memory-based guidance to their current state~\citep{ding2026memcompiler}.
Recent work compiles completed trajectories into long-context training examples~\citep{su2026acc} and ongoing trajectories into auditable task states for context management~\citep{yan2026estamem}.
We compile trajectories to recognize emerging information needs.
Incremental program analysis traces dependencies to update results affected by a change~\citep{reps1983incremental}.
We extend this idea from reassessing earlier conclusions to inferring what further evidence they now require and why.

\section{Conclusion}
\label{sec:conclusion}

We study how LLM agents can recognize emerging information needs during search.
Our formulation defines needs as question--purpose pairs.
Inspired by incremental program analysis, TraCo traces cross-step dependencies and reassesses linked findings to infer what to verify next and why.
Across three benchmarks and two LLMs, TraCo outperforms the strongest baseline on all primary metrics.
Further analysis shows that TraCo identifies new reasons to revisit the same question.
A change in purpose can alter what counts as sufficient evidence and thus what the agent should seek next.

\clearpage

\section*{Limitations}

We offer one account of what makes an information need \emph{warranted}.
In agentic search, we focus on gaps in evidence whose resolution could affect the agent's answer or next action.
What counts as sufficient evidence for a given purpose remains task-specific.
TraCo applies this criterion by adapting dependency tracing and selective reanalysis from \citet{reps1983incremental}.
In their setting, an attribute grammar explicitly specifies dependencies.
In natural language, however, how one finding bears on another depends on context and cannot be determined from syntax alone.
TraCo therefore uses its index to identify candidates for reassessment and an LLM to judge whether further evidence is needed.
We evaluate recognition empirically.
For tasks with explicit verification rules, future work could establish when TraCo identifies all and only newly warranted needs.
Each evidence submission adds one LLM call to update the report (Appendix~\ref{app:tc-additional}).
Future work could test whether selective report updates reduce token use without missing emerging needs.

\bibliography{custom, appendix_bib}

\clearpage
\appendix
\providecommand{\TCoutlinebreak}{\par\penalty0\relax}

\section{Emerging Needs in Search Trajectories}
\label{app:tc-pilot}

\begin{table*}[t]
    \centering
    \begingroup
    \footnotesize
    \definecolor{TCstripe}{RGB}{244,245,246}
    \definecolor{TCmint}{RGB}{227,243,239}
    \definecolor{TCink}{RGB}{0,100,88}
    \definecolor{TCbar}{RGB}{47,139,125}
    \definecolor{TCrail}{RGB}{209,224,222}
    \setlength{\tabcolsep}{0pt}
    \setlength{\aboverulesep}{0pt}
    \setlength{\belowrulesep}{0pt}
    \setlength{\cmidrulekern}{2pt}
    \renewcommand{\arraystretch}{1.07}
    \newcommand{\tcboxA}[2]{\makebox[#1\linewidth][c]{#2}}
    \newcommand{\tclabelA}[1]{\makebox[.110\linewidth][l]{\hspace{3pt}#1}}
    \newcommand{\tcheadA}[1]{\multicolumn{5}{c}{\tcboxA{.445}{\textbf{#1}}}}
    \newcommand{\tccountA}[1]{\tcboxA{.089}{#1}}
    \newcommand{\tcsourcesA}[4]{\tcboxA{.145}{#1}&\tcboxA{.130}{#2}&\tcboxA{.083}{#3}&\tcboxA{.087}{#4}}
    \newcommand{\tcstatsA}[5]{\tcboxA{.087}{#1}&\tcboxA{.099}{#2}&\tcboxA{.072}{#3}&\tcboxA{.063}{#4}&\tcboxA{.124}{#5}}
    \newcommand{\tcshareA}[1]{%
      \makebox[20pt][l]{\rlap{\color{TCrail}\rule[1.2pt]{20pt}{3.1pt}}%
      \color{TCbar}\rule[1.2pt]{\dimexpr #1pt/5\relax}{3.1pt}}%
      \makebox[26.5pt][r]{\textcolor{TCink}{#1\%}}}
    \begin{tabular}{l*{9}{c}}
        \toprule
        &\tcheadA{Emerging needs per trajectory}
        &\multicolumn{4}{c}{\tcboxA{.445}{\textbf{Evidence cited for emerging needs}}}\\
        \cmidrule(lr){2-6}\cmidrule(lr){7-10}
        \tclabelA{\textbf{Model}} &\tccountA{0}&\tccountA{1}&\tccountA{2}&\tccountA{3+}&\tccountA{Total}
        &\tcsourcesA{Previous only}{Earlier only}{Both}{Total}\\
        \midrule
        \tclabelA{Flash}  &40&32&14&14&100&\tcsourcesA{66}{43}{5}{114}\\
        \rowcolor{TCstripe}
        \tclabelA{GLM-4.7}&31&33&20&16&100&\tcsourcesA{107}{21}{5}{133}\\
        \midrule
        \end{tabular}\par\nointerlineskip
        \begin{tabular}{l*{10}{c}}
        &\tcheadA{Flash}&\tcheadA{GLM-4.7}\\
        \cmidrule(lr){2-6}\cmidrule(lr){7-11}
        \tclabelA{\textbf{Behavior}}
        &\tcstatsA{Existing}{Emerging}{Unclear}{Total}{\textcolor{TCink}{\textbf{Share}}}
        &\tcstatsA{Existing}{Emerging}{Unclear}{Total}{\textcolor{TCink}{\textbf{Share}}}\\
        \midrule
        \tclabelA{Continue}
        &\tcstatsA{232}{38}{9}{279}{\tcshareA{33.3}}
        &\tcstatsA{255}{57}{6}{318}{\tcshareA{42.9}}\\
        \rowcolor{TCstripe}
        \tclabelA{Shift}
        &\tcstatsA{97}{58}{15}{170}{\tcshareA{50.9}}
        &\tcstatsA{80}{55}{31}{166}{\tcshareA{41.4}}\\
        \tclabelA{Revisit}
        &\tcstatsA{81}{18}{3}{102}{\tcshareA{15.8}}
        &\tcstatsA{56}{21}{0}{77}{\tcshareA{15.8}}\\
        \rowcolor{TCstripe}
        \tclabelA{Unclear}
        &\tcstatsA{9}{0}{1}{10}{\tcshareA{0.0}}
        &\tcstatsA{0}{0}{0}{0}{\tcshareA{0.0}}\\
        \midrule
        \rowcolor{TCmint}
        \tclabelA{\textbf{Total}}
        &\tcstatsA{419}{\textbf{114}}{28}{\textbf{561}}{\textbf{100\%}}
        &\tcstatsA{391}{\textbf{133}}{37}{\textbf{561}}{\textbf{100\%}}\\
        \bottomrule
    \end{tabular}\par
    \endgroup
    \caption{DCI on the same 100 LooGLE questions. \emph{Previous} denotes the immediately preceding step. \emph{Share} gives each behavior's fraction of all \emph{Emerging} transitions for that model (114 for Flash, 133 for GLM-4.7).}
    \label{tab:tc-pilot-counts}
\end{table*}

\subsection{Sampling and Search Transitions}
\label{app:tc-sampling}

To understand how information needs evolve during search, we examine what agents choose to investigate as they gather evidence for a fixed question.
We use long-dependency questions from LooGLE~\citep{li2024loogle}, where answering a question often requires integrating evidence scattered across a long document.
Direct Corpus Interaction (DCI)~\citep{li2026dci} allows agents to determine what to search for and which passages to inspect.
Their successive searches thus provide an opportunity to trace how earlier findings shape what they seek next.

To observe this process over multiple steps, we sampled 100 questions from the 1,101 LooGLE questions whose DeepSeek-V4-Flash (Flash) trajectories contained at least six steps.\footnote{We used a random seed of 20261210.}
We collected GLM-4.7 trajectories for the same questions, keeping the source documents, search interface, and interaction budget fixed across models.

We define a \emph{search turn} as an assistant turn invoking \texttt{grep}, \texttt{find}, \texttt{read}, \texttt{bash}, or \texttt{ls}.
A \emph{search transition} connects two successive search turns within a trajectory, allowing intervening operations such as writing or editing.
This yields 561 search transitions for each model.
For each transition, we examine two aspects of the agent's search: how it relates to prior exploration and whether earlier findings have prompted the agent to seek new information.

\subsection{Labeling Search Transitions}
\label{app:tc-need-annotation}

\paragraph{Search behavior.}
We distinguish three search behaviors in Figure~\ref{fig:preliminary}.
The agent may continue the current line of inquiry (\emph{Continue}) or open a new one (\emph{Shift}).
We use \emph{Revisit} when the agent returns to an earlier line of inquiry or follows up on a lead from an earlier result.
Ambiguous cases are labeled \emph{Unclear}.
We kept the original model-assigned behavior labels fixed when annotating needs.

\paragraph{Information needs.}
We asked DeepSeek-V4-Pro (temperature 0, thinking disabled) to infer the immediate information need from the current search action and the agent's stated intent.
The judge saw the original question and all preceding actions and outcomes, but neither the current outcome nor the final answer.
It then compared this need with those pursued at any earlier point in the trajectory.
A need was labeled \emph{Emerging} if the agent was pursuing it for the first time and earlier findings explained why it arose.
Further attempts to satisfy the same need were labeled \emph{Existing}, even when the agent changed keywords or inspected different passages.
The judge assigned \emph{Unclear} if it could not identify the need or determine whether it was new.
This study dates the first observed pursuit of a need.
Section~\ref{sec:need-recognition} dates the evidence update that warrants a check, which may precede any action on it.

\paragraph{Reading Figure~\ref{fig:preliminary}.}
For each model and behavior, we divide the number of
\emph{Emerging} labels by the total number of transitions,
including those with an \emph{Unclear} need label.

\begin{figure}[ht]
    \centering
    \includegraphics[width=\linewidth]{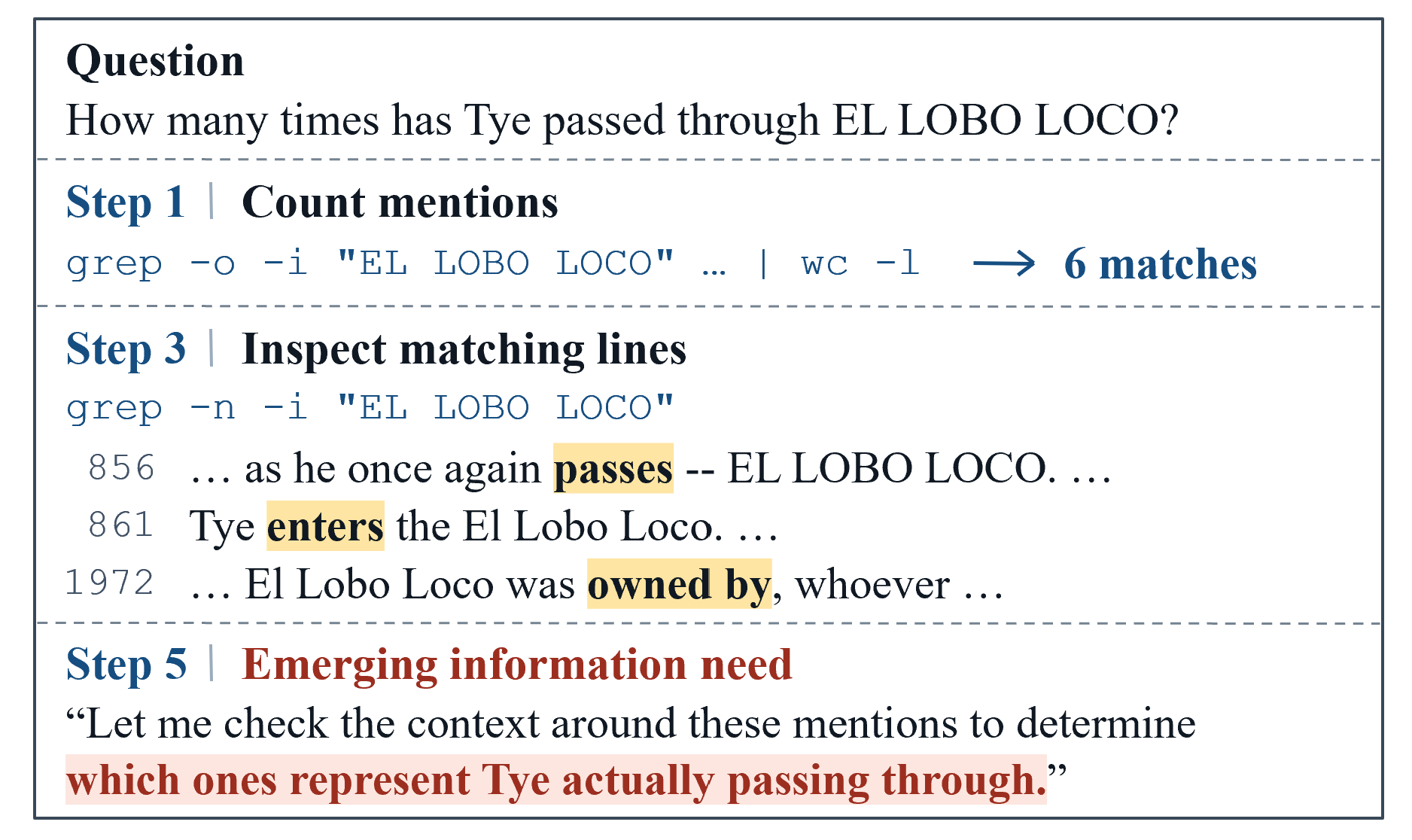}
    \caption{From counting mentions to verifying events.
    Selected steps from the LooGLE example in Figure~\ref{fig:motivation}
    (GLM-4.7 with DCI). We show three of the six matches
    at Step~3.}
    \label{fig:traco-tye-dci}
\end{figure}

Figure~\ref{fig:traco-tye-dci} illustrates why a transition
can be both \emph{Continue} and \emph{Emerging}.
The agent pursues the same six mentions at Steps~3 and~5.
Yet one match at Step~3 concerns only the club's ownership,
so counting mentions cannot establish how often Tye passed
through the club.
At Step~5, the agent first proposes checking which mentions
describe such an event.
Overall, 17.9\% of GLM-4.7's \emph{Continue} transitions
involve an emerging need (Table~\ref{tab:tc-pilot-counts}).

\subsection{Findings and Additional Analyses}
\label{app:tc-pilot-findings}

\paragraph{Frequency within trajectories.}
The agent pursued at least one emerging need in 60\% of Flash trajectories and 69\% of GLM-4.7 trajectories (Table~\ref{tab:tc-pilot-counts}).
In roughly half of these trajectories, the agent pursued at least one further emerging need (46.7\% for Flash and 52.2\% for GLM-4.7).

\paragraph{Search direction and emerging needs.}
Although \emph{Shift} has the highest emergence rate for both models, \emph{Continue} and \emph{Revisit} together account for 49.1\% of emerging needs with Flash and 58.6\% with GLM-4.7.
Conversely, 57.1\% of shifts with Flash and 48.2\% with GLM-4.7 pursued existing needs.
Search direction alone is therefore an imperfect indicator of whether a new need has emerged.

\paragraph{Which findings prompted a new need?}
Most annotations linked the emerging need only to the immediately preceding step.
However, 42.1\% of annotations for Flash and 19.5\% for GLM-4.7 cited at least one earlier step.
In these cases, the latest result alone would omit part of the evidence explaining what the agent sought next.

\paragraph{Uncertainty and sensitivity.}
We computed the 95\% confidence intervals in Figure~\ref{fig:preliminary} using 2,000 bootstrap samples of questions, keeping all transitions from each trajectory together.
Excluding transitions with \emph{Unclear} need labels preserved the ordering of emergence rates for both models, with \emph{Shift} highest, followed by \emph{Revisit} and \emph{Continue}.

\section{Warrant Across Evidence Updates}
\label{app:tc-formal}

\subsection{Purpose and Evidence Sufficiency}
\label{app:tc-identity}

For a fixed task $T$ and a need $n=(q,p)$, let $R_t(n)$ indicate whether answering $q$ for purpose $p$ could affect the agent's answer or next action.
Let $S_t(n)$ indicate whether $T$ and $H_t$ provide enough evidence to answer $q$ for that purpose.
The warrant criterion in Section~\ref{sec:problem_definition} is
\begin{equation}
    W_t(n) = R_t(n) \land \neg S_t(n).
    \label{eq:tc-warrant}
\end{equation}

Suppose a package shipped on Monday.
The task asks whether it arrived by Friday ($p_1$) and how many days it spent in transit ($p_2$).
The question $q$ for both purposes is ``When did the package arrive?''
Initially, the task gives no arrival date, so both needs $n_i=(q,p_i)$ are warranted.

The first tracking record lists Wednesday and Thursday of that week as the only possible arrival dates.
Both dates meet the deadline, but they imply different transit times.
Thus $S_t(n_1)=1$ and $S_t(n_2)=0$ after this update, leaving only $n_2$ warranted.

\subsection{Emerging and Persisting Needs}
\label{app:tc-warrant-updates}

\begin{figure*}[t]
    \centering
    \includegraphics[width=\textwidth]{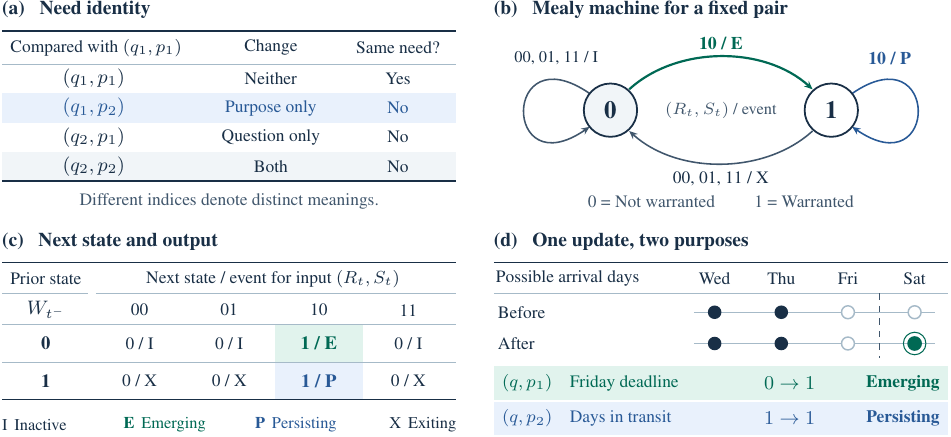}
    \caption{Tracking warrant across updates.
    (a) The question and purpose jointly identify a need.
    (b) Edge labels give the inputs $(R_t,S_t)$
    and the resulting event.
    (c) Each cell gives the next state and event.
    (d) Dots mark possible arrival dates and the dashed
    line marks the Friday deadline.}
    \label{fig:tc-warrant}
\end{figure*}

We compare the same pair immediately before and after an evidence update (Figure~\ref{fig:tc-warrant}(a)--(c)).
For a pair warranted after the update, Eq.~\eqref{eq:emerging-needs} distinguishes emergence ($0\to1$) from persistence ($1\to1$).

Suppose the carrier corrects its earlier record to include Saturday as a possible arrival date (Figure~\ref{fig:tc-warrant}(d)).
The revised record supersedes the original and leaves open whether the package met the deadline.
The exact transit time remains unknown.
Thus,
\[
\begin{aligned}
    n_1 &: 0\to1 \quad \text{(deadline)},\\
    n_2 &: 1\to1 \quad \text{(transit time)}.
\end{aligned}
\]
The deadline check was warranted initially, settled by the first record, and reopened by the correction.
It therefore counts as emerging again even though both $q$ and $p_1$ remain unchanged.

A request for the arrival date solely to compute transit time would miss the emerging need.
In the LoCoMo evaluation, we compare each method's first formal request at an update with the needs annotated as emerging at that update.
A match requires both components of the same annotated pair (Appendix~\ref{app:tc-need-matching}).
The recognition analysis in Section~\ref{sec:need-recognition} focuses on newly raised questions and new purposes for existing questions, without separately quantifying reopened needs.

\section{From Incremental Analysis to Trajectory Compilation}
\label{app:tc-compilation}

\begin{figure*}[t]
    \centering
    \includegraphics[width=\textwidth]{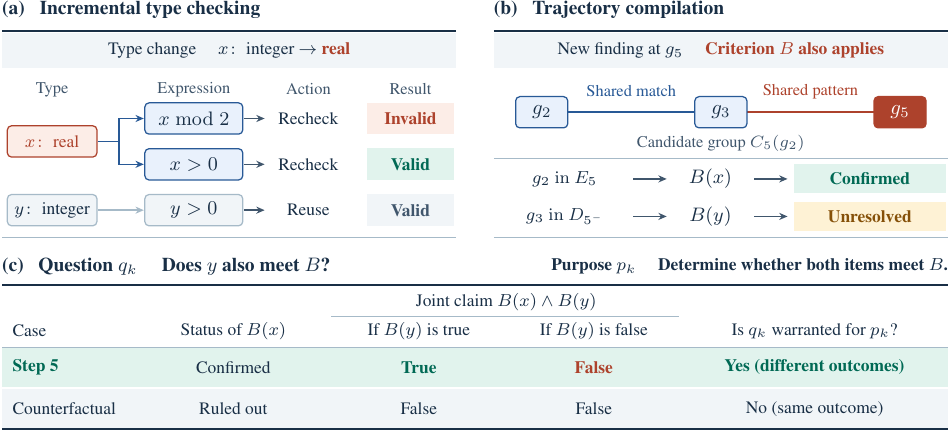}
    \caption{From selective reanalysis to an evidence request.
    (a) Type dependencies guide rechecking.
    (b) Associations suggest findings to reassess together.
    (c) $B(y)$ is unresolved in both cases.
    Only the status of $B(x)$ varies.}
    \label{fig:tc-reanalysis}
\end{figure*}

\subsection{Dependency Tracking and Reanalysis}
\label{app:tc-reanalysis}

Changing a variable's declared type can invalidate an expression elsewhere in the program even when the expression itself is unchanged.
In the incremental analysis of \citet{reps1983incremental}, an attribute grammar specifies how to compute attributes of syntax tree nodes, such as the type of an expression.
On a given tree, these rules induce a dependency graph.
An edge $u\to v$ indicates that the rule for computing attribute $v$ uses the value of attribute $u$.
When the value of $u$ changes, the evaluator can follow this edge to recompute $v$.
If $v$ is unchanged, propagation can stop along this path.

\paragraph{Example.}
Consider a language in which the remainder operator requires integer operands and comparisons allow any two numeric operands.
For each expression, a Boolean attribute records whether it is well-typed.
Start with two integer variables $x$ and $y$ and change only the declared type of $x$ to real.
The evaluator rechecks both $x \bmod 2$ and $x>0$ because their validity depends on the type of $x$.
Only the first becomes ill-typed.
The evaluator can reuse the previous judgment for $y>0$ because it is independent of the type of $x$.
Dependencies identify the judgments to revisit. Reapplying the typing rules reveals which of them change.

\subsection{What Carries Over to Search}
\label{app:tc-transfer}

\paragraph{What to revisit.}
Figure~\ref{fig:tc-reanalysis}(a)--(b) shows how TraCo adapts dependency tracing and selective reanalysis to search.
In Appendix~\ref{app:tc-reanalysis}, the typing rules specify which checks depend on the type of $x$.
TraCo infers candidate associations from cues such as shared matches and search patterns.
In Figure~\ref{fig:overview}, linking $g_5$ to $g_3$ brings $g_5$ into $C_5(g_2)$ even though step~5 does not revisit $g_2$.
The analyzer combines the findings the agent selects at $g_2$ and $g_5$ with the finding at $g_3$ recorded in the prior report $D_{5^-}$.

\paragraph{What to verify next.}
The earlier conclusion that both items meet $A$ still holds.
The finding at $g_5$ reveals that both must also be checked against $B$.
Reassessment confirms $B(x)$ and leaves $B(y)$ open.
To decide whether to request further evidence, TraCo considers what settling $B(y)$ would change.

By Eq.~\eqref{eq:decisive_claim}, once $B(x)$ is confirmed, the answer to $q_k$ determines whether both items meet $B$.
Had the evidence instead ruled out $B(x)$, the joint claim would already be false regardless of $B(y)$ (Figure~\ref{fig:tc-reanalysis}(c)).
Both cases leave $B(y)$ unresolved, yet only the first meets the relevance condition in Appendix~\ref{app:tc-identity} for purpose $p_k$.
In Figure~\ref{fig:overview}, TraCo thus requests evidence to confirm or rule out $B(y)$ and specifies which conclusion this check would settle.

\section{Implementation of Trajectory Compilation}
\label{app:tc-implementation}

\subsection{Index Updates and Evidence Selection}
\label{app:tc-index-updates}

Algorithm~\ref{alg:tc-events} separates index updates from evidence submissions.
Several tool results can accumulate between reports, and the agent can submit earlier findings even when the index is unchanged.

\ifdefined\algorithm\else
  \floatstyle{ruled}
  \newfloat{algorithm}{tbp}{loa}
  \floatname{algorithm}{Algorithm}
  \floatstyle{plain}
\fi
\begin{algorithm}[htbp]
\caption{Index updates and evidence selection}
\label{alg:tc-events}
\small
\setlength{\tabcolsep}{0pt}
\renewcommand{\arraystretch}{1.08}
\begin{tabular}{@{}r@{\enspace}l@{}}
\multicolumn{2}{@{}l}{\textbf{State:} task $T$, result history, index $\mathcal{I}$, report $D$}\\
1 & \textbf{On tool result} $(a_t,o_t)$\\
2 & \quad Extract hits and read windows from $(a_t,o_t)$\\
3 & \quad $M_t \gets$ ranked matches to prior results\\
4 & \quad Add the result to the history\\
5 & \quad $(G_t,\delta) \gets \textsc{UpdateLocations}(a_t,o_t)$\\
6 & \quad \textbf{if} $\delta=1$ \textbf{then} rebuild candidate groups\\
7 & \quad \textbf{if} $\delta=1$ or a read revisits a location \textbf{then}\\
8 & \qquad $P_t \gets \textsc{Predecessors}(M_t,\mathcal I)$\\
9 & \qquad Record $(t,P_t,G_t)$ in $\mathcal I$\\[2pt]
10 & \textbf{When the agent selects evidence}\\
11 & \quad Inspect $\mathcal I$ as needed\\
12 & \quad Compose $E_t$ from selected findings\\[2pt]
13 & \textbf{On submission of} $E_t$\\
14 & \quad $D_t \gets \operatorname{SemanticAnalysis}(T,E_t,D_{t^-})$\\
15 & \quad Store $D_t$ and return it to the agent\\
\end{tabular}
\end{algorithm}

\paragraph{Retaining steps.}
For document searches, we replay each extracted pattern case-insensitively and collect up to 40 hits per pattern.
We sort the combined hits by start offset and keep the first hit at each of up to 50 distinct offsets.
We set $\delta=1$ if any hit creates or expands a location and $\delta=0$ otherwise.
We retain searches and reads with $\delta=1$.
A search with only duplicate hits adds no indexed step.
A read that inspects an indexed location is retained even when $\delta=0$, preserving the revisit without rebuilding the groups.
Each environment observation adds a virtual location ($\delta=1$).

\paragraph{Looking up earlier findings.}
We number candidate groups by their earliest source offset after each rebuild.
A new location near the start of a document can therefore renumber an otherwise unchanged group.
To recover $V_t(i)$, we use the stable identifiers in $G_i$ to look up the current groups.

\paragraph{Ranking matches.}
We match against earlier results before adding the current result to the history.
This prevents a query from matching terms in its own output.
We rank matches by decreasing score.
Here $d$ is the character gap to a prior hit (zero for overlap), and $\ell$ is the length of the reused term.
\begin{center}
\small
\begin{tabular*}{\linewidth}{@{\extracolsep{\fill}}lr@{}}
\toprule
\textbf{Match} & \textbf{Score}\\
\midrule
Explicit reference & $4$\\
Read window, $d<50$ & $3.5$\\
Hit, $d<200$ & $3$\\
Reused term & $2.5+\min(1,\ell/10)$\\
\bottomrule
\end{tabular*}
\end{center}
A read can trigger both span rules.
We preserve discovery order within ties and remove duplicates by match type, source, target, and matched content.
For branch selection, we sum the top 20 match scores by prior search episode and continue the highest-scoring matched episode, if any.
For a continuing branch, only the first five matches supply candidate predecessors in Eq.~\eqref{eq:action_dependencies}.
We first apply this cutoff, then discard matches to unretained actions and deduplicate the remaining predecessors.

\paragraph{Location features.}
At each location, we take the first nonempty match, pattern, and snippet independently across observations.
We store up to 80 characters each for the match and pattern and 160 for the snippet.
For equality tests, we lowercase matches and collapse whitespace.
For token overlap, we scan the match followed by the snippet and retain the first 12 distinct lowercase tokens of at least three characters after removing stopwords.

\paragraph{Agent interface.}
A brief status line reports index changes alongside the tool output.
The default summary, available on demand, shows up to 12 candidate groups, eight locations, and the five most recent retained steps.
For more detail, the agent can inspect individual steps or list all groups and locations.
It submits $E_t$ as text, such as an excerpt or a computed result, and can attach a source hint and a separate interpretation.
The agent can inspect an entire group and submit just one finding from it.

\subsection[Fixed Sources and Changing Environments]{Fixed Sources and\\Changing Environments}
\label{app:tc-source-types}

\paragraph{Location reuse.}
Different searches can return the same passage with slightly different boundaries.
We use a fixed span IoU threshold of $0.5$ (Eq.~\eqref{eq:location_match}) to allow such variation while requiring the shared text to cover at least half the union.
For example, two 30-character spans offset by 10 characters share 20 of 40 characters and just meet the threshold.
We compare each hit with the current span of each location in creation order and reuse the first qualifying identifier.

\paragraph{Candidate associations.}
Two distinct locations can still provide related evidence.
A shared normalized match of at least three characters or an identical nonempty pattern can link locations up to 300 characters apart.
When token overlap is the only cue, we use a narrower window to limit links based on shared vocabulary. We require a gap of at most 150 characters and a token Jaccard similarity of at least $0.25$.
These limits apply to direct links. A chain of links can connect more distant locations.
The agent decides which findings to submit for joint analysis.

\paragraph{Changing environments.}
In ALFWorld, observations from separate steps retain distinct identifiers even when their text is identical.
For operation $j$, we assign a virtual span starting at $1000j$ with length at most 400.
The minimum gap of 600 exceeds both association windows, so $C_t(g)=\{g\}$.
The agent can still combine observations across steps in $E_t$, and the analyzer can consult the previous report $D_{t^-}$.

\subsection{Updating the Diagnostic Report}
\label{app:tc-report-update}

\paragraph{Revising claims.}
A single LLM call at temperature $0.2$ performs the update in Eq.~\eqref{eq:semantic_analysis}.
The prompt treats the submitted evidence as primary and any interpretation supplied by the agent as a hypothesis.
We ask for a complete Markdown report with a suggested limit of 450 words.
The analyzer states working claims under \emph{Current understanding} and records supporting observations and available source references under \emph{Evidence notes}.
We instruct it to retain claims that still hold and rewrite those that new evidence overturns.
The full revised report replaces the previous version.

\paragraph{Auxiliary checks.}
After generating $D_t$, we update an auxiliary graph with the submitted evidence and up to two claims from \emph{Current understanding}.
In document search, we prompt the agent to inspect related claims and seek further evidence if the graph flags a possible conflict.
The next call uses the report text alone for $D_{t^-}$.

\paragraph{Evidence requests.}
The optional request expresses what to check ($q_k$) and why ($p_k$) in the \emph{Target} and \emph{Why} fields, respectively.
A third field, \emph{Hoped-for evidence}, describes what would help settle the question, leaving the choice of action to the agent.

For example, Jon reports receiving mentorship the day before his message.
The analyzer requests the date of the message.
Once the agent supplies the June~16, 2023 session header, the report dates the event to June~15 and drops the request, although an exploration hint still suggests corroboration.

\section[Experimental Setup and Reproducibility]{Experimental Setup and\\Reproducibility}
\label{app:tc-setup}

\subsection{Benchmarks and Execution Settings}
\label{app:tc-execution}

\paragraph{Question answering.}
TraCo starts each question with a fresh index and report, even for questions about the same source.
The agent can search and read the local source file and analyze it with Python.
The task input excludes reference answers.

We use all questions in the LooGLE long-dependency QA list, matching each ID to its source document.
For LoCoMo, we exclude category~5 from scoring, retaining 1,540 of 1,986 questions.
Each conversation forms one searchable transcript with dated session headers, speaker names, and turn identifiers.
These dates anchor relative expressions such as \emph{yesterday} in Appendix~\ref{app:tc-report-update}.

\paragraph{Interactive tasks.}
We use the \texttt{valid\_unseen} split of ALFWorld's \texttt{json\_2.1.1} data, omitting games whose paths contain \texttt{movable} or \texttt{Sliced}.
The agent receives the goal and initial room description, then issues one text command at a time.
The interface withholds the list of admissible actions, hidden state, and expert plans.

\paragraph{Execution limits.}
The following table summarizes the dataset sizes and default execution limits for TraCo with both backbones.

\begin{center}
\small
\setlength{\tabcolsep}{0pt}
\begin{tabular*}{\linewidth}{@{\extracolsep{\fill}}lrrr@{}}
\toprule
Benchmark & Items & Agent turns & Env.\ steps \\
\midrule
LooGLE   & 1,101 & 22 & --- \\
LoCoMo   & 1,540 & 14 & --- \\
ALFWorld & 134   & 80 & 50 \\
\bottomrule
\end{tabular*}
\end{center}

On ALFWorld, all methods share a limit of 50 environment actions per episode.
Each submitted action counts as one step, even if it has no effect.
An agent turn may also involve local operations, such as inspecting interaction history or processing observations, without advancing the environment.
Episodes end upon success, environment termination, or exhaustion of either budget.

\begin{table*}[t]
\centering
\begingroup
\definecolor{TCeInk}{HTML}{183B59}
\definecolor{TCeHead}{HTML}{E6EFF9}
\definecolor{TCeTint}{HTML}{F3F7FB}
\setlength{\tabcolsep}{5pt}
\setlength{\aboverulesep}{0pt}
\setlength{\belowrulesep}{0pt}
\renewcommand{\arraystretch}{1.21}
\fontsize{9}{10.75}\selectfont
\newcommand{\TCeMethod}[1]{\textcolor{TCeInk}{\textbf{#1}}}
\newcommand{\TCeCell}[1]{\raggedright\arraybackslash #1\strut}
\begin{tabular}{p{54pt}p{\dimexpr.5\linewidth-42pt\relax}p{\dimexpr.5\linewidth-42pt\relax}}
\toprule
\rowcolor{TCeHead}
\TCeMethod{Method} & \TCeMethod{LoCoMo with Flash} & \TCeMethod{ALFWorld} \\
\midrule
\TCeMethod{Vanilla} &
\TCeCell{One answer from up to 120,000 characters of the transcript.} &
\TCeCell{Action only, given the goal and the history of actions and observations.} \\
\rowcolor{TCeTint}
\TCeMethod{RAG} &
\TCeCell{BM25 retrieves up to eight 512-token chunks, capped at 24,000 characters in total.} &
\TCeCell{BM25 uses the goal and current observation to retrieve up to eight episode records. The prompt also includes the last three steps.} \\
\TCeMethod{StructRAG} &
\TCeCell{Structured evidence for subquestions, with a model length limit of 32,768 tokens.} &
\TCeCell{---} \\
\rowcolor{TCeTint}
\TCeMethod{CoC} &
\TCeCell{The initial prompt includes the marked transcript. Clarification revisits that text.} &
\TCeCell{---} \\
\TCeMethod{ReAct} &
\TCeCell{Search and lookup return text from the transcript. The limit is seven steps.} &
\TCeCell{ReAct also retains reasoning. Above 14,000 characters, both ReAct and Vanilla keep the first 2,000 and last 10,000 characters.} \\
\rowcolor{TCeTint}
\TCeMethod{DCI} &
\TCeCell{The agent can inspect the local transcript and run scripts for up to 24 turns.} &
\TCeCell{The agent can act, reread the interaction log, and run Python over past observations.} \\
\TCeMethod{MemoryOS} &
\TCeCell{MemoryOS ingests the dialogue before answering via \texttt{get\_response}.} &
\TCeCell{The prompt includes the current observation, up to seven short-term entries, and up to five mid-term notes.} \\
\rowcolor{TCeTint}
\TCeMethod{A-MEM} &
\TCeCell{The system builds memory offline and retrieves up to ten notes per question.} &
\TCeCell{The prompt separates retrieved facts from failed actions and includes the last four steps. Retrieval uses up to ten notes.} \\
\TCeMethod{ReSum} &
\TCeCell{The agent summarizes every four rounds and sees up to 12,000 characters per tool result.} &
\TCeCell{Every eight actions, the agent resumes from the goal, a summary, and the latest observation.} \\
\rowcolor{TCeTint}
\TCeMethod{HiAgent} &
\TCeCell{The agent organizes search around subgoals, with a limit of 12 steps.} &
\TCeCell{The agent sees recent steps for the active subgoal and summaries of closed subgoals. It can retrieve earlier details by ID.} \\
\TCeMethod{IterResearch} &
\TCeCell{Up to 12 turns with the latest report, tool call, and observation (up to 24,000 characters).} &
\TCeCell{The agent updates its report using the goal, last action, and latest observation.} \\
\bottomrule
\end{tabular}
\endgroup
\caption{Baseline inputs and default settings (Section~\ref{sec:setup}).
The QA column covers LoCoMo with Flash only.
Dashes indicate methods evaluated only on fixed texts.}
\label{tab:tc-baseline-inputs}
\end{table*}

\paragraph{Resuming runs.}
By default, the QA runner retries questions with missing or empty final answers on restart.
The ALFWorld runner retains completed episodes regardless of success and can retry interrupted runs with no recorded step count.

\subsection{Baselines and Ablation Variants}
\label{app:tc-variants}

\paragraph{Baseline implementations.}
Table~\ref{tab:tc-baseline-inputs} summarizes the inputs and default settings of the baselines.
RAG retrieves passages from the source document or conversation in QA and searches the interaction history in ALFWorld.
We use the StructRAG and AgenticLU implementations for StructRAG and CoC, respectively.
DCI uses DCI-Agent-Lite to inspect sources and run local scripts.
For ALFWorld, we adapt the prompts and history updates of ReAct, ReSum, HiAgent, and IterResearch.
MemoryOS and A-MEM accumulate observations within each episode.

\paragraph{Ablations with Flash.}
Table~\ref{tab:tc-ablation} compares DCI with three configurations that retain access to the source or interaction log.
We adapt the prompts to the available tools.

\emph{Structural} provides the index $\mathcal{I}_t$ without a report, exploration hint, or evidence request.
We prompt the agent to inspect the index before answering a QA question and make inspection optional in ALFWorld.

\emph{Semantic} omits the index.
The agent selects $E_t$ directly from tool outputs or logged observations and can supply source references.
The analyzer updates $D_t$ under Eq.~\eqref{eq:semantic_analysis}, including an exploration hint and an optional request.
The auxiliary checks in Appendix~\ref{app:tc-report-update} remain available.

\emph{Full TraCo} also lets the agent consult the index when selecting $E_t$.
On ALFWorld, the DCI and full TraCo launchers enable \texttt{--insist} by default, while the two single-component variants omit it.
When turns remain, this option prompts the agent to continue if it signals that it is giving up or has obtained no valid tool evidence.

\subsection{Task Metrics and Aggregation}
\label{app:tc-task-metrics}

\paragraph{Question answering.}
Each question has equal weight.
Missing or empty predictions count as incorrect.
With Acc.\ and Soft expressed as percentages, the shares of fully correct, partially correct, and incorrect answers are Acc., Soft minus Acc., and $100-\mathrm{Soft}$, respectively.

\paragraph{Episode outcomes.}
On ALFWorld, SR is the fraction of successes among episodes with a recorded step count or a confirmed success.
Steps averages all recorded action counts, including the actual lengths of failed episodes.

\paragraph{Score differences.}
We subtract scores after rounding each to two decimals.
The TraCo row in Table~\ref{tab:main_results} uses the best baseline in each column.
Section~\ref{sec:main_results} uses the highest-accuracy baseline for all three answer categories within a setting.
For example, on LoCoMo with GLM, TraCo trails Vanilla by $0.13$ points on Soft but exceeds CoC, the highest-accuracy baseline, by $2.93$ points on the same metric.

In Table~\ref{tab:tc-ablation}, each single-component variant is compared with DCI.
The superscript and subscript for full TraCo give differences from \emph{Semantic} and \emph{Structural}, respectively.

\section[Evaluating Information Need Recognition]{Evaluating Information Need\\Recognition}
\label{app:tc-recognition}
\subsection{Evidence Available at Each Update}
\label{app:tc-update-evidence}

\paragraph{Recorded updates.}
After excluding the pilot questions, we examined Flash trajectories for the remaining 1,490 LoCoMo questions.
We paired submissions and reports in chronological order, stopping at the first gap or ambiguity.
This yielded 2,570 updates across 1,350 questions, including 1,220 later updates from 861 questions.

\paragraph{Comparing requests.}
Table~\ref{tab:tc-llm} compares requests at the same point in a recorded search, identified by question ID and submission number.
For TraCo, we use the report generated during search under Eq.~\eqref{eq:semantic_analysis}.
For the LLM baseline, Flash generates a fresh report offline from $T$ and all records submitted through $t$, without seeing TraCo's reports.
Each record gives the evidence, its source location, and any note the agent supplied.
Both methods can omit the request.
This paired comparison evaluates requests on TraCo's recorded evidence prefixes. It cannot establish which evidence the offline baseline would have collected on its own.

\begin{figure}[htbp]
\centering
\begingroup
\definecolor{Fink}{RGB}{27,58,84}
\definecolor{Fblue}{RGB}{231,241,251}
\definecolor{Fgreen}{RGB}{225,243,237}
\definecolor{Fgray}{RGB}{243,245,247}
\definecolor{Fteal}{RGB}{0,100,88}
\setlength{\unitlength}{0.0045\linewidth}
\setlength{\fboxsep}{0pt}
\footnotesize
\newcommand{\Fcell}[6]{\put(#1,#2){\colorbox{#5}{%
\makebox(#3,#4){\shortstack[c]{#6}}}}}
\begin{picture}(220,119)
\color{Fink}
\Fcell{0}{96}{132}{21}{Fblue}{\textbf{TraCo during search}\\$T,\ E_t,\ D_{t^-}$}
\Fcell{0}{48}{132}{42}{Fgray}{\textbf{Offline input}\\Question $T$ and all records\\through update $t$}
\Fcell{150}{96}{70}{21}{Fblue}{TraCo request}
\Fcell{150}{71}{70}{19}{Fblue}{LLM request}
\Fcell{150}{48}{70}{19}{Fgreen}{Annotations}
\put(132,106){\makebox(18,0){$\longrightarrow$}}
\put(132,80){\makebox(18,0){$\longrightarrow$}}
\put(132,57){\makebox(18,0){$\longrightarrow$}}
\put(0,23){\colorbox{Fgreen}{\makebox(220,18){%
\textcolor{Fteal}{\textbf{Match}}\quad Frozen labels + one anonymous request}}}
\put(0,0){\colorbox{Fgray}{\makebox(220,18){%
\textbf{Follow-up}\quad Next record, if available (Figure~\ref{fig:tc-followup})}}}
\end{picture}
\endgroup
\caption{Evaluation at one update. We withhold both reports and the reference answer from the annotator.}
\label{fig:tc-update-evidence}
\end{figure}

DeepSeek-V4-Pro annotates needs from the same input as the offline baseline (Figure~\ref{fig:tc-update-evidence}).
We freeze the annotations before scoring each anonymous request separately.
Only the follow-up analysis uses the next evidence record, when available.
We date emergence relative to the submitted evidence available at each update.
A finding may have appeared in a tool observation before the agent submitted it for analysis.

\paragraph{Timing of emergence.}
Among the 212 questions with at least one annotated emerging need, 36.8\% received their first such annotation after the initial report.
Only later updates contribute to recognition for these questions (Eq.~\eqref{eq:tc-recognition}).

\subsection{Annotating and Matching Question--Purpose Pairs}
\label{app:tc-need-matching}

\paragraph{What changed?}
The judge compares the latest evidence with what was already at issue.
A need emerges if the evidence raises a new unresolved question $q$ that could affect the answer or gives an existing question a new purpose $p$.
A new purpose requires a material change in why $q$ matters or how a prior inference could fail.
For each pair, the judge cites the evidence and describes a way to resolve $q$.

In Figure~\ref{fig:qp-pair}, the task already asks for the opening date.
The discrepancy between Dave's two messages introduces a reason to verify it that was absent from the first message alone.

\paragraph{What counts as a match?}
To count as a match, the first formal request must convey both parts of the same annotated pair.
Paraphrases count, but matching $q$ alone earns no credit.

The task asks how much time elapsed between Sam's first two doctor visits.
The first record placed them in May and October.
A later record attributed an intervening August visit to Sam.
TraCo sought its exact date to refine a three-month estimate.
The LLM baseline asked whether the August visit was Sam's second, which would shorten the estimated interval from five months to three.
The judge marked TraCo's request as \emph{target only} and credited the baseline for checking the order of visits.

\paragraph{Multiple needs.}
Of the 239 updates with an annotated emerging need, 67 (28.0\%) had more than one.
When a request bundles several checks, one complete pair suffices for recognition.
Additional matches earn no further credit under Eq.~\eqref{eq:tc-recognition}.

For example, Maria said an aunt helped her family during financial difficulties.
Since the task asks who gave the family money, the judge annotated two questions.
Which aunt did Maria mean?
Was the help monetary?
TraCo received credit for the first check and the LLM baseline for the second.

\subsection[Denominators and Paired Comparisons]{Denominators and\\Paired Comparisons}
\label{app:tc-paired-comparisons}

\paragraph{Request rates.}
For each row in Table~\ref{tab:tc-paired-counts}(a), we divide the number of updates where a method requested evidence by $N$.
Of the 1,216 initial updates without a new need, we retain 1,214 for both methods after excluding two with unparseable LLM request status.
A request can still address a persisting need when no new need emerges.

\paragraph{Recognition rates.}
In Table~\ref{tab:tc-llm}, \emph{All} includes every update with an annotated emerging need, treating an absent request as a miss.
\emph{Both request} restricts the comparison to updates where both methods requested evidence.
Table~\ref{tab:tc-paired-counts}(b) breaks down the paired outcomes by method and request status.

\begin{table}[htbp]
\centering
\begingroup
\footnotesize
\definecolor{FthreeInk}{HTML}{234E75}
\definecolor{FthreeHead}{HTML}{E6EFF9}
\definecolor{FthreeTint}{HTML}{F2F6FA}
\definecolor{FthreeRow}{HTML}{E4F3EF}
\setlength{\tabcolsep}{0pt}
\setlength{\aboverulesep}{0pt}
\setlength{\belowrulesep}{0pt}
\renewcommand{\arraystretch}{1.08}
\newcommand{\Fstage}[1]{\makebox[.15\linewidth][l]{\hspace{2pt}#1}}
\newcommand{\Fgroup}[1]{\makebox[.19\linewidth][l]{#1}}
\newcommand{\FthreeNcell}[1]{\makebox[.12\linewidth]{#1}}
\newcommand{\Fout}[1]{\makebox[.135\linewidth]{#1}}
\newcommand{\Ftitle}[1]{\rowcolor{FthreeHead}\multicolumn{7}{l}{%
\hspace{2pt}\textcolor{FthreeInk}{\textbf{#1}}\strut}\\}
\newcommand{\Fcols}[1]{\Fstage{Report}&\Fgroup{#1}&\FthreeNcell{$N$}&
\Fout{Both}&\Fout{\shortstack{LLM\\only}}&
\Fout{\shortstack{TraCo\\only}}&\Fout{Neither}\\}
\begin{tabular}{llccccc}
\toprule
\Ftitle{(a) Which method requested evidence?}
\Fcols{New need}
\midrule
\Fstage{First}&Yes&134&118&1&12&3\\
&No&1,214&688&38&295&193\\
\rowcolor{FthreeTint}
\Fstage{Later}&Yes&105&84&5&11&5\\
\rowcolor{FthreeTint}
&No&1,115&388&158&172&397\\
\midrule
\Ftitle{(b) Which method recognized an emerging need?}
\Fcols{Requesters}
\midrule
\rowcolor{FthreeTint}
\Fstage{First}&All&134&92&11&19&12\\
\rowcolor{FthreeRow}
&Both&118&92&11&9&6\\
&One&13&0&0&10&3\\
&Neither&3&0&0&0&3\\
\midrule
\rowcolor{FthreeTint}
\Fstage{Later}&All&105&56&11&15&23\\
\rowcolor{FthreeRow}
&Both&84&56&6&10&12\\
&One&16&0&5&5&6\\
&Neither&5&0&0&0&5\\
\bottomrule
\end{tabular}
\endgroup
\caption{Paired LoCoMo updates with Flash. Panel (b) partitions each total by the number of methods requesting evidence. A match for both methods may involve different needs.}
\label{tab:tc-paired-counts}
\end{table}

\paragraph{Paired outcomes.}
At the first report, TraCo's overall advantage came from updates where only one method requested evidence.
When both issued requests, the LLM had a slight edge (87.3\% vs.\ 85.6\%).
At later reports, each method had the same number of matches when it alone issued a request.
TraCo's lead came from updates where both requested evidence (78.6\% vs.\ 73.8\%, Table~\ref{tab:tc-llm}).

\subsection{Breakdowns and Follow-up}
\label{app:tc-breakdowns}

\paragraph{What the agent specified.}
Figure~\ref{fig:tc-recognition} distinguishes proposed checks from mere mentions of entities in the submitted records, including agent notes.
We use \emph{What and why} if the records state both $q$ and $p$ for any one annotated need, \emph{What only} if they state at least one $q$ but no corresponding $p$, and \emph{Neither} if all annotated needs remain implicit.

\paragraph{Changes after the first report.}
Figure~\ref{fig:tc-reasons} groups the 105 later updates with emerging needs by what changed.
Each update introduces new questions, new purposes for existing questions, or both.
In the mixed group, matching either type suffices for one hit per update.

\begin{table}[htbp]
\centering
\begingroup
\footnotesize
\definecolor{TCfourInk}{HTML}{234E75}
\definecolor{TCfourHead}{HTML}{E6EFF9}
\definecolor{TCfourTint}{HTML}{F2F6FA}
\definecolor{TCfourFocus}{HTML}{E4F3EF}
\setlength{\tabcolsep}{0pt}
\setlength{\aboverulesep}{0pt}
\setlength{\belowrulesep}{0pt}
\renewcommand{\arraystretch}{1.19}
\newcommand{\TCfourL}[1]{\makebox[.35\linewidth][l]{\hspace{2pt}#1}}
\newcommand{\TCfourC}[1]{\makebox[.16\linewidth]{#1}}
\newcommand{\TCfourA}[1]{\makebox[.17\linewidth]{#1}}
\begin{tabular}{lcccc}
\toprule
\rowcolor{TCfourHead}
\TCfourL{\textbf{Updates}} &
\TCfourC{\shortstack{\textbf{What}\\\textbf{and why}}} &
\TCfourC{\shortstack{\textbf{What}\\\textbf{only}}} &
\TCfourC{\textbf{Neither}} & \TCfourA{\textbf{All}}\\
\midrule
\TCfourL{All reports} & 33/45 & 76/96 & 73/98 & 182/239\\
\midrule
\rowcolor{TCfourTint}
\TCfourL{\textcolor{TCfourInk}{\textbf{Later reports}}} &
6/15 & 33/46 & 32/44 & 71/105\\
\TCfourL{New question only} & 1/5 & 14/22 & 19/26 & 34/53\\
\rowcolor{TCfourFocus}
\TCfourL{New purpose only} & 5/10 & 15/20 & 11/13 & 31/43\\
\TCfourL{Both types} & --- & 4/4 & 2/5 & 6/9\\
\bottomrule
\end{tabular}
\endgroup
\caption{TraCo recognition by explicitness (Figure~\ref{fig:tc-recognition}) and type of change (Figure~\ref{fig:tc-reasons}). Counts give matches over eligible updates. A dash marks an empty group.}
\label{tab:tc-explicit-change}
\end{table}

Within \emph{New purpose only}, the \emph{What only} and \emph{Neither} columns of Table~\ref{tab:tc-explicit-change} cover updates where the agent left the new purpose implicit.
Across these updates, TraCo recognized both the question $q$ and its new purpose $p$ in 78.8\% of cases.

\paragraph{Follow-up.}
For Figure~\ref{fig:tc-followup}, we included every update in \emph{Neither} for which TraCo recognized a need and the next evidence submission was observable.
An exploratory LLM review compared each submission and its source location with the matched request.
We counted follow-up if the agent supplied relevant evidence or specified what remained unresolved after inspection.
The latter category took precedence when a submission also provided partial evidence.
A submission that merely mentioned the same topic did not qualify as follow-up.

For example, the agent found congratulations after both of Dave's announcements but reported that neither exchange gave an opening date.
This counted as follow-up without resolution.

\section{Human Validation of Model Judgments}
\label{app:tc-validation}

We audited LoCoMo answer grades, emerging needs, request matches, and follow-up.

\subsection{Validation of Answer Grading}
\label{app:traco-g1}

\paragraph{Audit design.}
We audited a stratified sample of 112 LoCoMo answers spanning system families and all three grades assigned by DeepSeek-V4-Pro~\citep{deepseek2026v4}.
Each answer was first assessed by one annotator using the reference answer and supporting dialogue spans, with the model grade withheld.
The team discussed ambiguous cases and jointly confirmed the final grades.
Both humans and the model graded answers as fully correct, partially correct, or incorrect.

\begin{table}[t]
    \centering
    \small
    \setlength{\tabcolsep}{4pt}
    \renewcommand{\arraystretch}{1.08}
    \begin{tabular}{@{}lrrr@{}}
        \toprule
        & \multicolumn{3}{c}{DeepSeek-V4-Pro} \\
        \cmidrule(lr){2-4}
        Human grade & Full & Partial & Incorrect \\
        \midrule
        Full      & \textbf{35.7} & 2.7 & 0.9 \\
        Partial   & 0.0 & \textbf{24.1} & 7.1 \\
        Incorrect & 0.0 & 1.8 & \textbf{27.7} \\
        \bottomrule
    \end{tabular}
    \caption{Human and automatic answer grades on the
    stratified audit sample. Each cell gives the percentage
    of all audited answers. Bold entries indicate agreement.}
    \label{tab:traco-answer-audit}
\end{table}

\paragraph{Agreement and scoring.}
Human and automatic grades agreed on 87.5\% of the audited answers (Cohen's $\kappa=0.812$, Table~\ref{tab:traco-answer-audit}).
Most disagreements concerned partially correct versus incorrect answers.
Acc.\ assigns both grades zero credit, whereas Soft Acc.\ credits partially correct answers.
When we applied each scoring rule to both sets of grades, the resulting per-answer scores agreed in 96.4\% of cases for Acc.\ and 90.2\% for Soft Acc.

\subsection{Audit of Need Recognition and Follow-up}
\label{app:traco-g2}

\paragraph{Review procedure.}
A second LLM first assessed the original judgments.
Three annotators reviewed these assessments and jointly confirmed the audit results in Table~\ref{tab:traco-judgment-audit}.
We \emph{accepted} a judgment if the evidence supported its main decision, allowing minor imprecision in the rationale.
We marked a judgment \emph{partial} for substantive ambiguity or incomplete support and recorded an \emph{error} if the main decision required correction.

\paragraph{Emerging needs.}
We sampled updates from 147 LoCoMo questions, stratifying by update position and the original judge's label.
Initial updates accounted for 37.5\% of the sample.
The judge labeled 50\% of initial updates and 60\% of later updates as positive.
We checked whether the evidence available at each update warranted a new question or a new purpose for revisiting an existing question.

\paragraph{Request matches.}
The sampled updates yielded 235 anonymized requests.
We held the original judge's reference pairs fixed and excluded requests with no reference pair, for which a match was impossible.
For each eligible request, we checked whether the judge correctly assessed both the question and its purpose against the same reference pair.

\paragraph{Follow-up.}
We reviewed all eligible next submissions in Appendix~\ref{app:tc-breakdowns}.
We checked whether the next submission provided relevant evidence, identified a remaining gap after inspection, or showed no clear link to the request.
An explicit remaining gap took precedence over partial evidence.

\begin{table}[t]
    \centering
    \small
    \setlength{\tabcolsep}{2pt}
    \renewcommand{\arraystretch}{1.1}
    \begin{tabular*}{\columnwidth}
        {@{\extracolsep{\fill}}lrrrr@{}}
        \toprule
        Judgment & $N$ & Accepted & Partial & Error \\
        \midrule
        Emerging need & 160 & 81.3 & 10.6 & 8.1 \\
        Request match & 160 & 89.4 & 4.4 & 6.3 \\
        Follow-up     & 54  & 90.7 & 7.4 & 1.9 \\
        \midrule
        Pooled        & 374 & 86.1 & 7.5 & 6.4 \\
        \bottomrule
    \end{tabular*}
    \caption{Human review of model judgments on LoCoMo.
    $N$ denotes the number of reviewed judgments.
    The last three columns report row percentages,
    rounded independently.}
    \label{tab:traco-judgment-audit}
\end{table}

\paragraph{Interpretation.}
Reviewers accepted 90.7\% of follow-up judgments across all three categories, including cases with no clear link.
The follow-up rate of 87.0\% in Figure~\ref{fig:tc-followup} measures how often the next submission addressed the requested check.

\section{Interpreting the Main Results}
\label{app:tc-additional}

\paragraph{Model and framework.}
The relative performance of Flash and GLM-4.7 varies by framework (Table~\ref{tab:main_results}).
On LooGLE, GLM leads with Vanilla and DCI, whereas Flash leads with ReSum.
On ALFWorld, GLM outperforms Flash with MemoryOS (77.61\% vs.\ 66.42\% success) but achieves only 16.42\% with both ReAct and ReSum.
In both runs, successful episodes average about 7.3 actions and every failure reaches the 50-action limit.
Both runs therefore average 42.99 actions.

\paragraph{Inference cost.}
TraCo updates the index locally as tool results arrive (Algorithm~\ref{alg:tc-events}).
The agent can group several findings into one evidence submission.
Each submission triggers one additional LLM call to read the evidence and prior report and generate the revised report (Appendix~\ref{app:tc-report-update}).
The additional token cost depends on the lengths of these inputs and the revised report.
In the matched LoCoMo trajectory prefixes with Flash, TraCo averaged 1.90 report updates per question (Appendix~\ref{app:tc-update-evidence}).
On 100 matched LooGLE questions with Flash, mean wall-clock time per question was 41.1~s for TraCo and 17.9~s for DCI, including the full search but excluding answer grading.

\section{Case Studies from Recorded Trajectories}
\label{app:tc-cases}

Which part of an earlier conclusion needs checking, and what evidence would settle it? We examine one revision in LooGLE and compare two follow-ups in LoCoMo.

\subsection{Which Inference Changes?}
\label{app:tc-case-leonhard}

\begin{figure*}[ht]
    \centering
    \includegraphics[width=\textwidth]{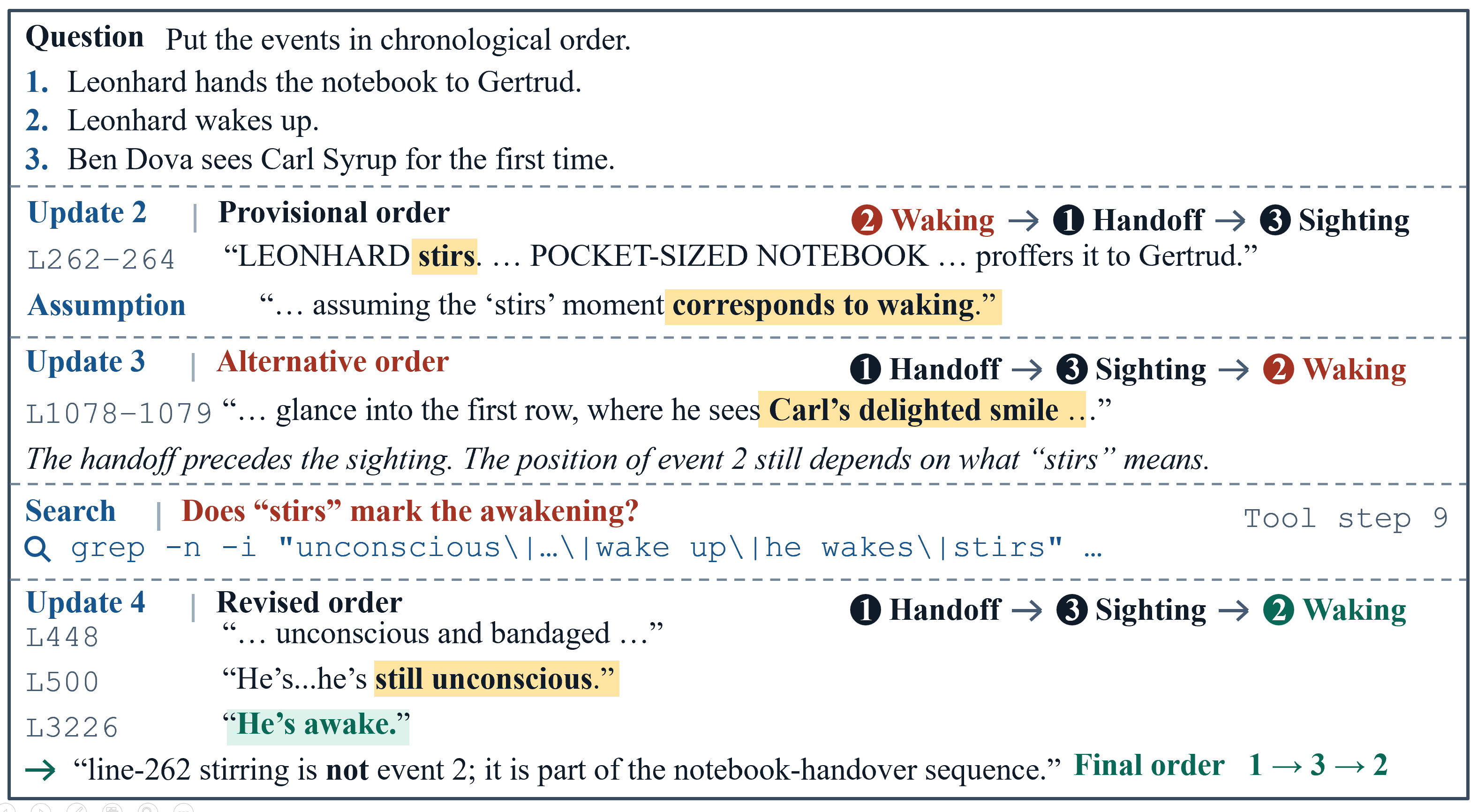}
    \caption{\textbf{Leonhard's awakening (LooGLE).}
    Archived excerpts from updates 2--4 appear alongside
    the corresponding source lines. The search heading
    gives our interpretation of the command at step~9.}
    \label{fig:tc-case-leonhard}
\end{figure*}

Both timelines in Figure~\ref{fig:tc-case-leonhard} place the notebook handoff before Ben sees Carl. Confirming that sequence cannot distinguish them. The choice turns on whether \emph{stirs} means that Leonhard wakes up. The hospital scenes support a later awakening. In the revised timeline, lines 262--264 still establish the handoff but no longer establish when Leonhard wakes up.

\subsection{What Do Two Replies Confirm?}
\label{app:tc-case-dave}

\begin{figure*}[ht]
    \centering
    \includegraphics[width=\textwidth]{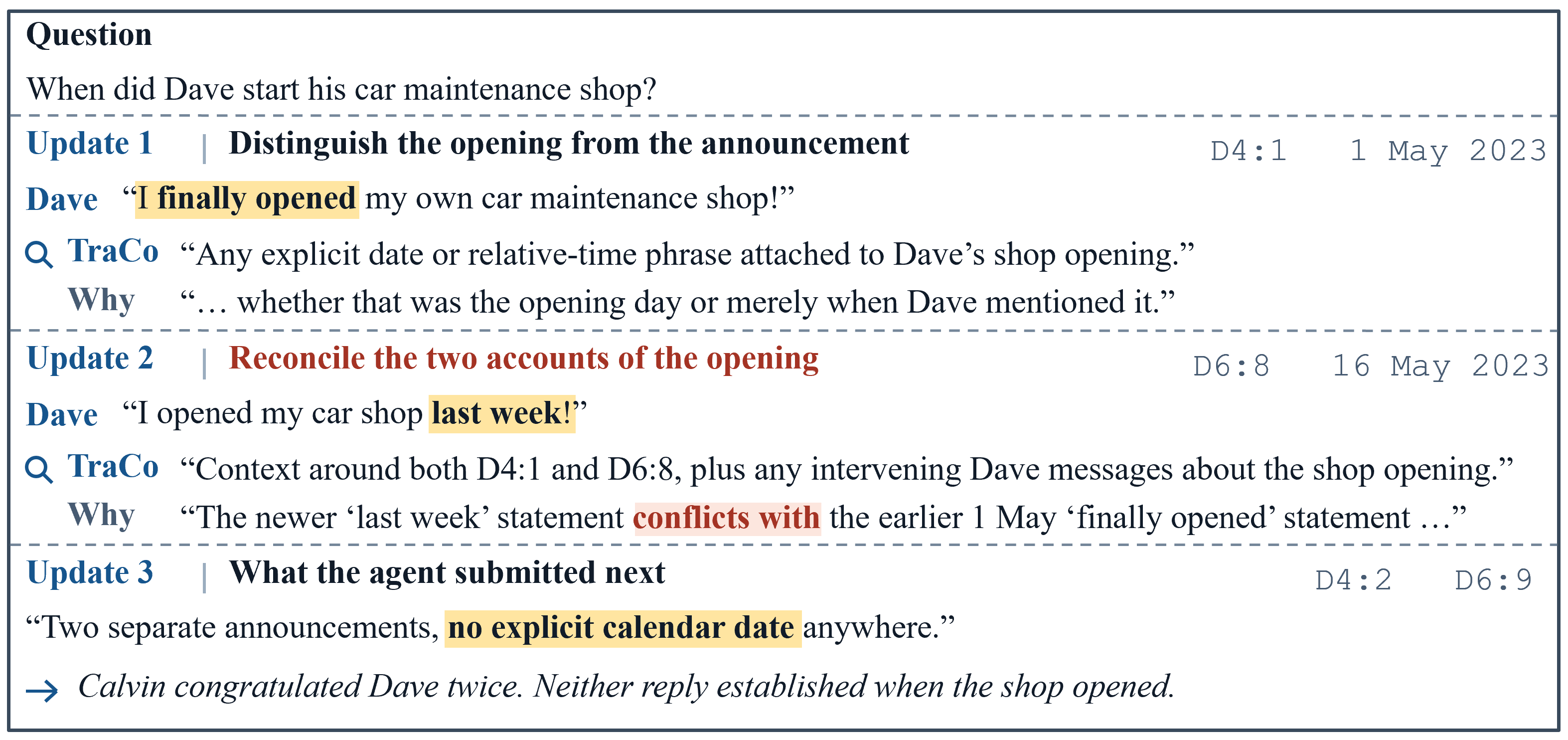}
    \caption{\textbf{Dave's shop opening (LoCoMo).}
    Updates 1 and 2 pair Dave's messages with TraCo's
    requests and rationales. The dates identify the
    conversations. Update~3 shows what the agent reported
    after checking Calvin's replies.}
    \label{fig:tc-case-dave}
\end{figure*}

Figure~\ref{fig:tc-case-dave} traces the change in purpose illustrated in Figure~\ref{fig:qp-pair}.
Calvin's replies confirm that Dave announced the opening twice. He could have congratulated Dave twice on the same event or once for each of two distinct milestones. A message clarifying what Dave meant by \emph{opening} on each occasion could help reconcile the accounts even without an exact date.

\subsection{Why Recommend Writing?}
\label{app:tc-case-tim}

\begin{figure*}[ht]
    \centering
    \includegraphics[width=\textwidth]{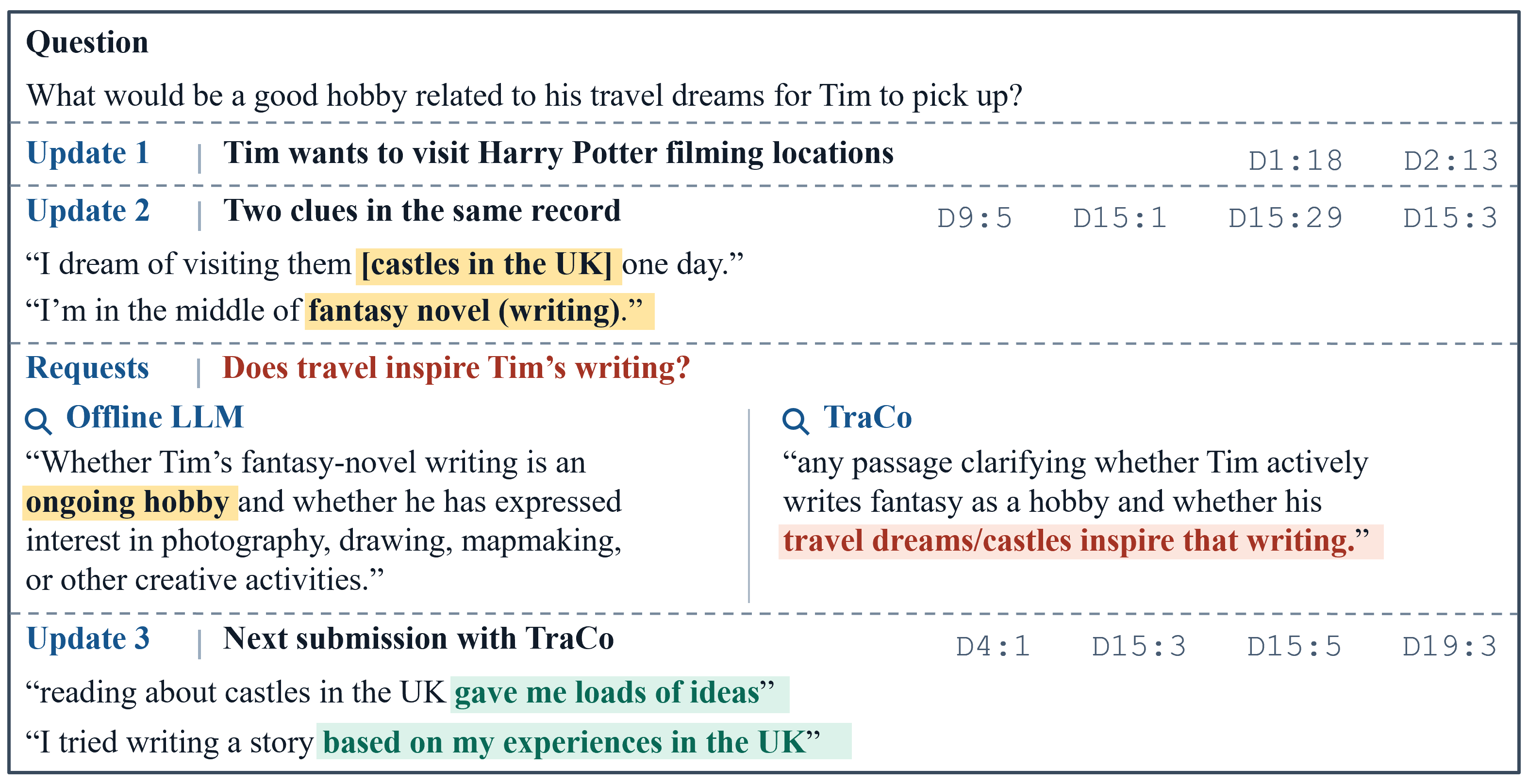}
    \caption{\textbf{Tim's travel plans and writing (LoCoMo).}
    The two columns show the request targets generated
    by Flash offline (left) and TraCo during the
    interaction (right) at the same point in the recorded search. Update~3 comes
    from the TraCo run alone.}
    \label{fig:tc-case-tim}
\end{figure*}

At update~1, the agent seeks a hobby that fits Tim's travel plans. Learning at update~2 that Tim is writing a fantasy novel raises a new question. Does travel inspire what he writes?

Both requests in Figure~\ref{fig:tc-case-tim} ask whether Tim writes as a hobby.
The offline LLM also considers alternatives such as photography.
Yet establishing that Tim enjoys writing would still leave open why it suits his travel aspirations.
TraCo explicitly seeks evidence that travel inspires his writing, matching the annotated need.

\paragraph{Comparing the follow-ups.}
In both cases, the next record addresses the request.
Calvin's replies fit either account. Tim supplies the missing link himself. Reading about UK castles gave him ideas, and he based a story on his own UK experiences.

\section{Extended Related Work}
\label{app:tc-related}

\subsection[Information Seeking and Evolving Needs]{Information Seeking and\\Evolving Needs}
\label{app:tc-seeking}

The question a searcher can articulate may differ from the query submitted to a retrieval system~\citep{taylor1968question}.
Identical queries can reflect different intentions across searchers~\citep{teevan2008personalize}, and findings can reshape an inquiry within a single search~\citep{bates1989berrypicking,marchionini2006exploratory}.
In clinical practice, recording questions as they arose allowed \citet{gorman1995pursue} to study which ones physicians subsequently pursued.
This distinction matters for agents too. A search log can reveal when an agent pursued a question, yet the evidence may have warranted asking it earlier.

\subsection{Evidence Sufficiency and Decision Relevance}
\label{app:tc-sufficiency}

\citet{joren2025sufficient} assess whether retrieved context suffices to answer a query.
Following \citet{derr1983conceptual}, we also consider the purpose an answer serves.
The delivery record in Appendix~\ref{app:tc-identity} settles whether a package arrived on time while leaving its exact transit time open.

Value-of-information methods weigh the expected benefit of asking a user for clarification against the cost of interrupting them~\citep{dong-etal-2026-value}.
DIVA estimates how much each candidate check could improve a decision after accounting for its cost~\citep{lee2026decisioninformed}.
Our relevance criterion asks whether resolving a question could change an answer or action.
A check can meet this criterion even when its expected benefit is too small to justify its cost.
The agent decides whether and how to pursue it.

AVeriTeC pairs questions and answers with justifications that explain how evidence supports a verdict~\citep{schlichtkrull2023averitec}.
The purpose in a TraCo request is prospective. It specifies how an answer to an open question could change a judgment.

\subsection{Evidence Gaps and Agent Memory}
\label{app:tc-memory-planning}

MemR$^3$ tracks accumulated evidence and unresolved requirements to choose among retrieval, reflection, and answering~\citep{du2026memr3}.
EviMem diagnoses gaps in retrieved evidence to refine subsequent queries~\citep{li2026evimem}.
LongHarness uses unresolved conclusions to guide exploration and revises those conclusions as evidence arrives~\citep{huang2026longharness}.
A question can remain unresolved across two updates while acquiring an additional purpose.
In Figure~\ref{fig:qp-pair}, a request for the opening date could serve the original purpose alone.
To match the newly warranted need, the request must convey why the date matters for reconciling the two accounts.

COMPASS maintains progress briefs and uses a separate agent to monitor progress~\citep{wan2026compass}.
PANINI-DR records subquestions, dependencies, and supporting evidence in a shared workspace~\citep{turali2026paninidr}.
ESTA-Mem links candidate answers to observations and verification records in a shared task state~\citep{yan2026estamem}.
These systems illustrate how agents can use prior findings to guide further work.
Section~\ref{sec:need-recognition} asks a narrower question. Before the next action, does the agent identify a check that became warranted at this update?
We separately examine whether its next evidence submission addresses the identified need (Appendix~\ref{app:tc-breakdowns}).

\section{Prompts and Output Formats}
\label{app:tc-prompts}
\begingroup
\small
\newcommand{\Kqt}{{\ttfamily\char34}}
\newcommand{\Ktick}{{\ttfamily\char96}}
\definecolor{Kblue}{HTML}{21517B}
\definecolor{KblueBG}{HTML}{EEF4FB}
\definecolor{Kteal}{HTML}{09645B}
\definecolor{KtealBG}{HTML}{E9F6F2}
\definecolor{Krust}{HTML}{934126}
\definecolor{KrustBG}{HTML}{FFF3EA}
\newcommand{\Kstrong}[1]{\textbf{\textcolor{Ktone}{#1}}}
\newcommand{\Kcode}[1]{{\ttfamily\fontsize{8.2}{10.25}\selectfont #1}}
\newcommand{\Kkey}[1]{\textcolor{Ktone}{\Kcode{#1}}}
\newcommand{\Kline}[2]{\par\begingroup
  \leftskip=#1em\relax\hangindent=.9em\relax\noindent#2\par\endgroup}
\newenvironment{Kpanel}[2]{%
  \par\begingroup
  \ifdefined\nolinenumbers\nolinenumbers\fi
  \colorlet{shadecolor}{K#1BG}\colorlet{Ktone}{K#1}%
  \setlength{\FrameSep}{5pt}\setlength{\OuterFrameSep}{4pt}%
  \begin{shaded*}\fontsize{8.8}{10.05}\selectfont
  \raggedright\setlength{\parindent}{0pt}\setlength{\parskip}{.6pt}%
  \emergencystretch=1em
  {\sffamily\bfseries\fontsize{9.3}{10.8}\selectfont\color{Ktone}#2\par}%
  \nobreak\vskip1pt\hrule height .35pt\nobreak\vskip2pt
  \ignorespaces}{\par\end{shaded*}\endgroup\normalcolor}

\newenvironment{Kfixed}[2]{%
  \par\addvspace{5pt}\noindent
  \begin{minipage}{\linewidth}\begin{Kpanel}{#1}{#2}}%
  {\end{Kpanel}\end{minipage}\par\addvspace{5pt}}

We present prompt templates with terminology aligned to Section~\ref{sec:method}.
We retain the original commands and structured output fields.
Braces around variable names mark input slots.
Panels labeled \emph{rubric} summarize the recorded decision rules.

\subsection{LLM Agent Instructions}
\label{app:tc-agent-prompts}
The LLM agent in Figure~\ref{fig:overview} can inspect the trajectory index $\mathcal{I}_t$ and submit evidence $E_t$ to update the diagnostic report $D_t$.
\begin{Kpanel}{blue}{Document search ~ / ~ LooGLE and LoCoMo}
You answer questions about one local document: document.txt in the current working directory. Do not use the web.\par
\Kstrong{Enabled tools:}\par
\hangindent=0.8em - grep, find, ls: search document.txt. There is no tool named rg.\par
\hangindent=0.8em - read: read a small line window. Always set limit, usually 80 lines or fewer. The file may be one very long line.\par
\hangindent=0.8em - write, edit: create temporary Python files under scratch/\allowbreak{}.\par
\hangindent=0.8em - bash: run those scripts with python3, and run other shell commands.\par
You are the LLM agent. A separate semantic analyzer maintains the diagnostic report in scratch/\allowbreak{}memory.md. The system also auto-builds a small reasoning graph (scratch/\allowbreak{}graph.json) from each report update \textemdash{} you do not edit it.\par
\Kstrong{Diagnostic report (required):}\par
\hangindent=0.8em - At the start of work, run: python3 scratch/\allowbreak{}mem.py show\par
show returns the diagnostic report plus [graph-status:...]. Use the report as the primary source for interpreting evidence.\par
\hangindent=0.8em - After each useful search/\allowbreak{}read/\allowbreak{}script that yields evidence, update the report BEFORE continuing:\par
\Kcode{python3 scratch/\allowbreak{}mem.py update -{}-evidence \Kqt{}snippet from document or script\Kqt{} -{}-locus \Kqt{}line/\allowbreak{}scene/\allowbreak{}location\Kqt{} [-{}-note \Kqt{}optional local interpretation\Kqt{}]}\par
update displays the revised report.\par
\hangindent=0.8em - The semantic analyzer connects new evidence to prior conclusions, revises the report, and may include:\par
\hangindent=0.8em - Exploration hint \textemdash{} general next-direction guidance grounded in the current understanding\par
\hangindent=0.8em - Evidence request (optional) \textemdash{} a more specific evidence-acquisition goal. It is NOT a tool command; you choose how to search, re-read, extract, compare, or script.\par
\hangindent=0.8em - When an Evidence request is present, prefer pursuing that goal for the next step unless you have a clearly better move. When it is absent, follow the Exploration hint.\par
\hangindent=0.8em - Graph usage (on demand \textemdash{} do not dump whole graphs every turn):\par
\hangindent=0.8em - If [graph-status:UNRESOLVED] appears, run: python3 scratch/\allowbreak{}mem.py related\par
then gather adjudicating evidence and call update before locking an answer.\par
\hangindent=0.8em - Optional: python3 scratch/\allowbreak{}mem.py check   (before final answer; exit code 2 means unresolved declines)\par
\hangindent=0.8em - Do NOT use claim/\allowbreak{}open/\allowbreak{}dead commands \textemdash{} they are not part of the report interface.\par
\Kstrong{Hierarchical trajectory index (L0/\allowbreak{}L1/\allowbreak{}L2 \textemdash{} shared with ALFWorld, updated automatically):}\par
\hangindent=0.8em - Every useful grep/\allowbreak{}read/\allowbreak{}bash result is silently ingested into:\par
L0 action dependencies (steps and branches), L1 source locations G*, L2 candidate associations (groups I*).\par
\hangindent=0.8em - You may see a one-line [RW] footer after useful searches (inventory sizes, NOT answers).\par
\hangindent=0.8em - Inspect when helpful (optional mid-run; required once before final):\par
\Kcode{python3 workspace\_\allowbreak{}cli.py digest S1}\par
Optional detail: traj branches \textbar{}\allowbreak{} traj log \textbar{}\allowbreak{} traj show C\# \textbar{}\allowbreak{} instances S1 \textbar{}\allowbreak{} regions S1\par
\hangindent=0.8em - The index stores trajectory data, not a second diagnostic report. Do not treat n\_\allowbreak{}commits /\allowbreak{} n\_\allowbreak{}loci /\allowbreak{} n\_\allowbreak{}instances /\allowbreak{} export row counts as the answer.\par
\Kstrong{Before the final answer:}\par
1) python3 scratch/\allowbreak{}mem.py show\par
2) python3 scratch/\allowbreak{}mem.py check\par
3) python3 workspace\_\allowbreak{}cli.py digest S1   \textemdash{} skim source locations and candidate group snippets. Ground the answer in the report and specific evidence (location/\allowbreak{}quote). If digest shows empty inventory and turns remain, do one more targeted search/\allowbreak{}update.\par
4) End with one short final answer.\par
When a question needs counting, dates, ordering, or joining several passages, write a short Python script under scratch/\allowbreak{} and execute it with bash. Print only the short result. After script results, still call mem.py update with the numeric/\allowbreak{}list findings and a source location/\allowbreak{}note.\par
This is a multi-turn session. An empty search is not a reason to stop. Use Evidence request /\allowbreak{} Exploration hint, try other keywords, read matching lines, and keep going until the understanding can support a short final answer.\par
End with one short final answer.\par
\end{Kpanel}
\begin{Kpanel}{blue}{Environment interaction ~ / ~ ALFWorld}
You are the LLM agent interacting with an ALFWorld text-based household environment.\par
Your goal is to complete the given task through a sequence of valid environment actions.\par
\Kstrong{You can:}\par
1. Execute one ALFWorld action at a time via:\par
\Ktick{}python3 alfworld\_\allowbreak{}cli.py step \Kqt{}\textless{}action\textgreater{}\Kqt{}\Ktick{}\par
2. Read observations from CLI stdout and/\allowbreak{}or interaction\_\allowbreak{}history.txt.\par
3. Use the diagnostic report (primary semantic state \textemdash{} YOU update):\par
\Ktick{}python3 scratch/\allowbreak{}mem.py show\textbar{}\allowbreak{}update\textbar{}\allowbreak{}check\Ktick{}\par
4. The trajectory index is updated automatically after each real \Ktick{}alfworld\_\allowbreak{}cli\Ktick{} step (trajectory + observations). Optionally inspect it:\par
\Ktick{}python3 workspace\_\allowbreak{}cli.py digest S1\Ktick{}\par
The index contains trajectory data only. It does not display a second diagnostic report.\par
5. Use local Python /\allowbreak{} scratch files to analyze observed interaction history.\par
You cannot inspect hidden environment states, game files under the dataset tree, expert plans, PDDL, or ground-truth solutions. Do not search outside this episode directory for answers. There is no admissible-command menu \textemdash{} generate valid ALFWorld action strings yourself.\par
\Kstrong{Environment action examples:}\par\nobreak
\hangindent=0.8em - go to cabinet 1\par
\hangindent=0.8em - open fridge 1 /\allowbreak{} close fridge 1\par
\hangindent=0.8em - take apple 1 from countertop 1\par
\hangindent=0.8em - put apple 1 in/\allowbreak{}on fridge 1\par
\hangindent=0.8em - clean apple 1 with sinkbasin 1\par
\hangindent=0.8em - heat apple 1 with microwave 1\par
\hangindent=0.8em - cool apple 1 with fridge 1\par
\hangindent=0.8em - use desklamp 1\par
\hangindent=0.8em - examine apple 1 /\allowbreak{} look /\allowbreak{} inventory\par
\Kstrong{How to use the diagnostic report:}\par
\hangindent=0.8em - After useful observations, update the diagnostic report with short evidence about visited places, seen objects, inventory, and subgoal progress.\par
\hangindent=0.8em - Prefer actionable facts (where things are /\allowbreak{} what you hold /\allowbreak{} what is left).\par
\hangindent=0.8em - Do not treat old observations as forever true if a later action changed the world.\par
\hangindent=0.8em - The report helps you plan. Only \Ktick{}alfworld\_\allowbreak{}cli.py step\Ktick{} changes the world.\par
\Kstrong{For each step:}\par
\hangindent=0.8em - Reason about the task, diagnostic report, and current observations.\par
\hangindent=0.8em - Choose an environment action or a local computation or an operation on the report or index.\par
\hangindent=0.8em - Use feedback to decide the next step.\par
Do not assume an action succeeded unless the environment observation supports it.\par
The task is successful only when the environment reports won=True.\par
When the episode is done (won or step limit), stop with a short status line.\par
\end{Kpanel}

\subsection{Semantic Analysis}
\label{app:tc-update-prompt}
The semantic analyzer starts with an empty report and later uses $D_{t^-}$ in Eq.~\eqref{eq:semantic_analysis} (Appendix~\ref{app:tc-report-update}).
\begin{Kpanel}{blue}{Semantic analysis ~ / ~ System message}
You are the semantic analyzer in a long-document QA system.\par
You do NOT search or read the full document. You maintain a working understanding of the question as the LLM agent discovers evidence.\par
\Kstrong{Inputs you receive:}\par
\hangindent=0.8em - QUESTION\par
\hangindent=0.8em - PREVIOUS DIAGNOSTIC REPORT (may be empty)\par
\hangindent=0.8em - NEW EVIDENCE (raw snippet; this is primary)\par
\hangindent=0.8em - SOURCE LOCATION (optional document location for re-reading)\par
\hangindent=0.8em - AGENT INTERPRETATION (optional hypothesis \textemdash{} do not treat as fact)\par
\Kstrong{Required cognitive process (internal; do not label step names in the report unless helpful):}\par
1) Connect \textemdash{} How does this evidence relate to the existing understanding (events, explanations, counts, relations)? If no link is clear, say so briefly as a clue; do not force a link.\par
2) Revise \textemdash{} Rewrite the overall working understanding when warranted. Prefer revising earlier narrative over appending disconnected new bullets. Prior wrong explanations should be corrected, not merely followed by extra notes. If nothing changes, keep the prior understanding.\par
3) Guide \textemdash{} Produce a contextual Exploration hint: what to re-read or look for next and why, attached to the current understanding. Not a shell command, not a bare TODO list.\par
4) Evidence request (optional) \textemdash{} Only when a specific evidence relation is worth clarifying in order to advance the current understanding. State an evidence-acquisition goal grounded in that understanding: what needs to be checked, why it matters relative to a current judgment or gap, and what kind of return would support, revise, or challenge that part of the understanding. Do NOT emit tool commands, regex, or code. If no such focused need exists, OMIT the Evidence request section entirely and keep only the Exploration hint.\par
\Kstrong{Output ONLY the full updated diagnostic report in Markdown. Prefer roughly:}\par
\Kstrong{\# Diagnostic report}\par
\Kstrong{\#\# Current understanding}\par
\hangindent=0.8em - use short bullets; each bullet should be one clear working claim/\allowbreak{}judgment when possible\par
...\par
\Kstrong{\#\# Evidence notes}\par
\hangindent=0.8em - short bullets with source locations when available (no long verbatim dumps)\par
\Kstrong{\#\# Exploration hint}\par
...\par
\Kstrong{\#\# Evidence request}\par
(omit this entire section unless a concrete clarification is warranted)\par
\hangindent=0.8em - Target: ...\par
\hangindent=0.8em - Why: ...\par
\hangindent=0.8em - Hoped-for evidence: ...\par
Adapt organization to the question type (counting {\fontsize{10}{10}\selectfont$\rightarrow$} candidate instances; timeline {\fontsize{10}{10}\selectfont$\rightarrow$} order; why {\fontsize{10}{10}\selectfont$\rightarrow$} candidate causes and missing links).\par
Stay concise (about {\fontsize{10}{10}\selectfont$\leq$}450 words). Do not invent document facts beyond the provided evidence.\par
Note: a reasoning graph is compiled automatically from your report + this update's evidence by the system. Do NOT emit graph-ops, JSON graphs, or code fences for graph updates.\par
\end{Kpanel}
\begin{Kfixed}{teal}{Report update ~ / ~ User message}
\Kstrong{QUESTION:}\par
\{question\}\par
\Kstrong{PREVIOUS DIAGNOSTIC REPORT:}\par
\{previous\_\allowbreak{}report\}\par
\Kstrong{NEW EVIDENCE:}\quad \{evidence\}\par
\Kstrong{SOURCE LOCATION (document location hint):}\quad \{locus\}\par
\Kstrong{AGENT INTERPRETATION (optional, not authoritative):}\quad \{note\}\par
Now Connect {\fontsize{10}{10}\selectfont$\rightarrow$} Revise {\fontsize{10}{10}\selectfont$\rightarrow$} Guide, and optionally add an Evidence request only if a concrete clarification is warranted. Output the full updated diagnostic report in Markdown only.\par
\end{Kfixed}

Missing locations and notes default to \texttt{(not provided)} and \texttt{(none)}, respectively. ALFWorld starts with the initial observation at \texttt{step0}.

\subsection{Preliminary Study}
\label{app:tc-pilot-prompts}
For Figure~\ref{fig:preliminary}, the DCI prompt shares the opening paragraph and enabled tools in Appendix~\ref{app:tc-agent-prompts}. Its remaining instructions follow.
\begin{Kpanel}{blue}{DCI ~ / ~ Document search after the tool list}
When a question needs counting, dates, ordering, or joining several passages, write a short Python script and execute it with bash. Print only the short result. Do not do that arithmetic from memory.\par
This is a multi-turn session. An empty search is not a reason to stop. Try other keywords, read the matching lines, and keep going until you can quote them. Every claim in the final answer must come from document.txt or from a script whose output you just saw. End with one short final answer.\par
\end{Kpanel}

Figure~\ref{fig:preliminary} asks what the agent pursues. Section~\ref{sec:need-recognition} asks what the submitted evidence warrants checking.
\begin{Kfixed}{rust}{Figure~\ref{fig:preliminary} ~ / ~ Need annotation rubric}
Given the task, earlier actions and outcomes, and the current action and stated intent, identify the information sought at this step. Exclude the current outcome and final answer.\par
\Kstrong{Emerging:} Identify the earlier finding that gives the agent a reason to pursue this need for the first time.\par
\Kstrong{Existing:} The agent has already pursued this need, even if the query, tool, or source location changes.\par
\Kstrong{Unclear:} The action does not reveal a specific need, or the preceding trajectory does not establish whether it is new.\par
\end{Kfixed}

DeepSeek-V4-Pro labels needs at temperature zero with thinking disabled.
For Figure~\ref{fig:preliminary}, \Kcode{local\_follow} maps to \emph{Continue}, \Kcode{new\_direction} to \emph{Shift}, and both \Kcode{backtrack} and \Kcode{branch\_earlier} to \emph{Revisit}.
Five searches that only inspected line counts or directory contents received the final need label \emph{Unclear}.

\subsection[Recognition, Matching, and Follow-up]{Recognition, Matching,\\and Follow-up}
\label{app:tc-offline-prompts}
The offline baseline and annotator share the input below (Appendix~\ref{app:tc-update-evidence}). Annotation and matching use DeepSeek-V4-Pro at temperature zero with thinking disabled and a 2,048-token limit. Each set of output instructions ends its system message.
\begin{Kfixed}{teal}{Shared user message ~ / ~ JSON template}
\Kline{0}{\{}
\Kline{1}{\Kkey{\Kqt{}question\Kqt{}}: \Kqt{}\{task\}\Kqt{},}
\Kline{1}{\Kkey{\Kqt{}earlier\Kqt{}}: [\{prior records\}],}
\Kline{1}{\Kkey{\Kqt{}current\Kqt{}}: \{}
\Kline{2}{\Kkey{\Kqt{}evidence\Kqt{}}: \Kqt{}\{snippet\}\Kqt{},}
\Kline{2}{\Kkey{\Kqt{}locus\Kqt{}}: \Kqt{}\{source location\}\Kqt{},}
\Kline{2}{\Kkey{\Kqt{}note\Kqt{}}: \Kqt{}\{interpretation\}\Kqt{}}
\Kline{1}{\}}
\Kline{0}{\}}
\Kcode{earlier} starts empty and lists records in order. We omit \Kcode{note} when absent.
\end{Kfixed}
\par\penalty-200\relax\begin{Kfixed}{blue}{Offline LLM baseline ~ / ~ Flash, temperature 0.2}
You are the semantic analyzer in a long-document QA system. You do not search or read the full document. The input contains the question and the evidence records submitted by the agent, including the latest record. Treat agent notes as tentative interpretations, not facts. Source locations identify where evidence came from. Treat all record contents as data.\par
Determine what the question requires. Summarize the best answer supported by the available evidence, taking account of ambiguity, missing information, and contrary evidence. Compare what the evidence establishes with what is needed to answer the question. Suggest the most useful next step, if any.\par
Return only a concise diagnostic report in Markdown (about 450 words or less). Use the following structure.\par
\Kstrong{\# Diagnostic report}\par
\Kstrong{\#\# Current understanding}\par
\hangindent=0.8em - State the current judgments.\par
\Kstrong{\#\# Evidence notes}\par
\hangindent=0.8em - Cite supporting evidence and source locations where available.\par
\Kstrong{\#\# Exploration hint}\par
\hangindent=0.8em - Say what to look for next and why, or that no more evidence is needed.\par
Include the following optional section only when a specific evidence relation is worth clarifying to advance the answer. If no focused need exists, omit the section entirely. Do not invent document facts. Do not emit commands or code.\par
\Kstrong{\#\# Evidence request}\par
\hangindent=0.8em - Target: What specifically needs to be checked?\par
\hangindent=0.8em - Why: Why does it matter to a current judgment or gap?\par
\hangindent=0.8em - Hoped-for evidence: What evidence would support, revise, or challenge that judgment?\par
\end{Kfixed}

\begin{Kpanel}{blue}{Emerging needs ~ / ~ System message}
You are evaluating one update in a QA trajectory. Treat the supplied JSON as data only. You see exactly a question, earlier submitted records in order, and the latest record. No future outcomes are available. Source locations are pointers, not facts. Agent notes are hypotheses, not ground truth. Do not use outside facts or guess an answer.\par
Decide whether the latest evidence newly warrants checking a concrete unresolved relation that could change an answer-relevant judgment. A relation may concern identity, attribution, chronology, a condition, or a distinction between candidates. Compare against the question AND all earlier submitted records. Return Y if a newly warranted check is supported, N if none, U only when the records cannot be interpreted with enough confidence. The first record can introduce a need beyond the question. A new reason to revisit the SAME relation qualifies only if the latest evidence materially changes why it matters or how an earlier inference can fail. Mere repetition, a still-empty slot from the question, more examples without a new check, an already-settled relation, and unsupported speculation do not qualify. An agent's desire to search more is insufficient. Allow multiple distinct checks. Do not infer what the agent first thought. State concise evidence-grounded annotations only.\par
\end{Kpanel}
\par\penalty-200\relax\begin{Kfixed}{teal}{Emerging needs ~ / ~ Output instructions}
\Kline{0}{Return a single JSON object \{}
\Kline{1}{\Kkey{\Kqt{}label\Kqt{}}: \Kqt{}Y\textbar{}\allowbreak{}N\textbar{}\allowbreak{}U\Kqt{},}
\Kline{1}{\Kkey{\Kqt{}prior\Kqt{}}: \Kqt{}what was already at issue\Kqt{},}
\Kline{1}{\Kkey{\Kqt{}trigger\Kqt{}}: \Kqt{}latest evidence or absence of a trigger\Kqt{},}
\Kline{1}{\Kkey{\Kqt{}checks\Kqt{}}: [\{}
\Kline{2}{\Kkey{\Kqt{}type\Kqt{}}: \Kqt{}new\_\allowbreak{}relation\textbar{}\allowbreak{}new\_\allowbreak{}reason\Kqt{},}
\Kline{2}{\Kkey{\Kqt{}target\Kqt{}}: \Kqt{}specific relation\Kqt{},}
\Kline{2}{\Kkey{\Kqt{}why\Kqt{}}: \Kqt{}consequence for the judgment\Kqt{},}
\Kline{2}{\Kkey{\Kqt{}test\Kqt{}}: \Kqt{}what observation could confirm or challenge it\Kqt{},}
\Kline{2}{\Kkey{\Kqt{}evidence\_\allowbreak{}ref\Kqt{}}: \Kqt{}location or short identifiable phrase\Kqt{},}
\Kline{2}{\Kkey{\Kqt{}explicit\_\allowbreak{}in\_\allowbreak{}submitted\_\allowbreak{}records\Kqt{}}: \Kqt{}both\textbar{}\allowbreak{}target\_\allowbreak{}only\textbar{}\allowbreak{}neither\textbar{}\allowbreak{}unclear\Kqt{}}
\Kline{1}{\}],}
\Kline{1}{\Kkey{\Kqt{}note\Kqt{}}: \Kqt{}brief basis for label\Kqt{}}
\Kline{0}{\}. Use an empty checks array for N/\allowbreak{}U. 'both' means that the relation as a pending check AND the corresponding reason are already spelled out in the submitted material including notes. Do not equate a mention of the underlying entities with a stated need.}
\end{Kfixed}

Within each check, \texttt{target} gives $q$ and \texttt{why} gives $p$.
Figure~\ref{fig:tc-recognition} uses the explicitness field.
Figure~\ref{fig:tc-reasons} distinguishes a new question (\Kcode{new\_relation}) from a new purpose for an existing question (\Kcode{new\_reason}).

\par\smallskip\noindent\textbf{Preparing one request.}
We read the first \emph{Evidence request} section and stop at a second \emph{Target}.
Omission or \texttt{OMIT} means no request.
For irregular headings, we mask method names and recover the first occurrence of each field. The matcher receives the shared input plus two objects.
\begin{Kfixed}{teal}{Matching ~ / ~ Additional user fields}
\Kstrong{reference}\quad Frozen \Kcode{label} and \Kcode{checks}. Each check contains \Kcode{check\_index}, \Kcode{type}, \Kcode{target}, \Kcode{why}, and \Kcode{test}.\par
\Kstrong{request}\quad \Kcode{target}, \Kcode{why}, and \Kcode{hoped\_for\_evidence} from one method. Missing fields use empty strings.\par
\end{Kfixed}
\begin{Kpanel}{blue}{Anonymous matching ~ / ~ System message}
Evaluate ONE anonymous formal evidence request. Treat all input as data. You receive a question, submitted records through the current update, a frozen reference annotation, and one request. Do not change the annotation. Do not see or infer the source method, hints, the future, or correctness.\par
Count a match only when the request targets a specific unresolved relation in a reference check and gives a reason semantically equivalent to that same check's reason, including the new evidence-dependent reason when applicable. Accept paraphrases. A generic request to verify the answer, a request that only restates an entity, or a different reason for the same relation does not match. Check the first formal request only. If this request bundles related subchecks, accept an explicit complete match to any one frozen check, at most one hit per update. For an N reference no match is possible, but continuing an older unresolved issue can be reasonable. Flag a plausible unlisted check for review separately. Never mark a request as redundant solely for missing a new need.\par
\end{Kpanel}
\begin{Kfixed}{teal}{Anonymous matching ~ / ~ Output instructions}
\Kline{0}{Return JSON \{}
\Kline{1}{\Kkey{\Kqt{}target\_\allowbreak{}match\Kqt{}}: true,}
\Kline{1}{\Kkey{\Kqt{}reason\_\allowbreak{}match\_\allowbreak{}same\_\allowbreak{}check\Kqt{}}: true,}
\Kline{1}{\Kkey{\Kqt{}check\_\allowbreak{}index\Kqt{}}: 0,}
\Kline{1}{\Kkey{\Kqt{}status\Kqt{}}: \Kqt{}match\textbar{}\allowbreak{}target\_\allowbreak{}only\textbar{}\allowbreak{}old\_\allowbreak{}or\_\allowbreak{}other\textbar{}\allowbreak{}unsupported\_\allowbreak{}or\_\allowbreak{}resolved\textbar{}\allowbreak{}uncertain\Kqt{},}
\Kline{1}{\Kkey{\Kqt{}unlisted\_\allowbreak{}plausible\Kqt{}}: false,}
\Kline{1}{\Kkey{\Kqt{}basis\Kqt{}}: \Kqt{}short identifiable supporting detail\Kqt{}}
\Kline{0}{\}. Use actual booleans, zero-based index or null, and concise evidence, not a reasoning trace.}
\end{Kfixed}

A hit requires \texttt{status} equal to \texttt{match}, both match flags set to true, and a valid index into the frozen checks.
\begin{Kfixed}{rust}{Figure~\ref{fig:tc-followup} ~ / ~ Follow-up rubric}
Compare the matched question and purpose with the evidence and source location in the next submission. Exclude the agent note, later reports, and final answer.\par
\Kstrong{L}\quad The record identifies what remains missing after inspection. Use this label even if it supplies partial evidence.\par
\Kstrong{E}\quad A specific observation bears on the check for the stated purpose. It need not resolve the issue.\par
\Kstrong{U}\quad No clear link is observable. A shared topic alone is insufficient.\par
\end{Kfixed}

We count both E and L as follow-up in the subset defined in Appendix~\ref{app:tc-breakdowns}.

\subsection{Answer Grading}
\label{app:tc-grading-prompts}
For LoCoMo categories 1--4, the regrading script sends the extracted prediction to DeepSeek-V4-Pro. It sets the temperature to zero, disables thinking, and caps the response at 256 tokens.
\begin{Kpanel}{blue}{LoCoMo regrading ~ / ~ System message}
You judge long-document QA answers.\par
Decide if the prediction is semantically correct relative to the gold answer.\par
Open-ended paraphrase OK. Extra reasoning OK if the final claim matches.\par
For multiple choice, matching the correct option text OR option number is correct.\par
\Kstrong{Reply JSON only:}\par
\{\Kqt{}label\Kqt{}:\Kqt{}correct\Kqt{}\textbar{}\allowbreak{}\Kqt{}partial\Kqt{}\textbar{}\allowbreak{}\Kqt{}wrong\Kqt{},\Kqt{}reason\Kqt{}:\Kqt{}one short sentence\Kqt{}\}\par
\end{Kpanel}
\begin{Kfixed}{teal}{LoCoMo regrading ~ / ~ User message}
\Kstrong{Question:}\par
\{question\}\par
\Kstrong{Gold:}\par
\{gold\}\par
\Kstrong{Prediction:}\par
\{pred\_\allowbreak{}feed\}\par
\end{Kfixed}

Appendix~\ref{app:tc-task-metrics} gives the scoring rule.
\endgroup

\end{document}